\pdfoutput=1
\documentclass[final,5p,times,twocolumn]{elsarticle}

\usepackage{amssymb}
\usepackage{amsmath}
\usepackage{bm}
\usepackage{enumitem}
\usepackage{subcaption}
\usepackage{tikz}

\usepackage{booktabs}
\usepackage{algorithm}
\usepackage[noend]{algpseudocode}
\usepackage{tabularx}
\usepackage{makecell}
\usepackage[normalem]{ulem}
\usepackage{xcolor}
\usepackage{multirow}
\usepackage{xspace}
\definecolor{ivcblue}{rgb}{0.26,0.74,0.95}
\usepackage[breaklinks=true,colorlinks,bookmarks=false,citecolor=ivcblue,linkcolor=red,urlcolor=ivcblue]{hyperref}
\usepackage{orcidlink}
\makeatletter\newcommand{\eadname}[1]{\global\@eadauthor={#1}}\makeatother

\journal{Journal of Visual Communication and Image Representation}

\definecolor{darkgreen}{rgb}{0.0, 0.5, 0.0}

\newcommand{\PhotoRes}{\mathcal{R}_{trg}}
\newcommand{\PhotoResHat}{\hat{\mathcal{R}}_{trg}}
\newcommand{\SOTA}{state-of-the-art \xspace}
\newcommand{\ImageStitching}{IS\xspace}
\newcommand{\GroundTruth}{GT\xspace}

\begin{document}

\begin{frontmatter}

\title{Beyond Image Stitching: A Novel Formulation of Image Stitching \\ Based on Geometric and Photometric Consistency\tnoteref{am}}
\tnotetext[am]{This is the accepted manuscript of an article published in \emph{Journal of Visual Communication and Image Representation}. The final version is available at \url{https://doi.org/10.1016/j.jvcir.2026.105022}. \textcopyright\ 2026. This manuscript version is made available under the CC-BY-NC-ND 4.0 license \url{https://creativecommons.org/licenses/by-nc-nd/4.0/}.}

\author[tmc]{\texorpdfstring{Yuki Kondo\,\orcidlink{0000-0002-5263-8722}\corref{cor}}{Yuki Kondo}}\eadname{Yuki Kondo}\ead{yuki_kondo_ab@mail.toyota.co.jp}
\author[tmc]{\texorpdfstring{Takayuki Kanai\,\orcidlink{0009-0007-0060-4145}}{Takayuki Kanai}}\eadname{Takayuki Kanai}\ead{takayuki_kanai@mail.toyota.co.jp}
\author[tmc]{\texorpdfstring{Kota Shinjo\,\orcidlink{0009-0000-5754-9545}}{Kota Shinjo}}\eadname{Kota Shinjo}\ead{kota_shinjo@mail.toyota.co.jp}
\author[kyoto-u]{\texorpdfstring{Ken Sakurada\,\orcidlink{0000-0003-3386-1547}}{Ken Sakurada}}\eadname{Ken Sakurada}\ead{sakurada@i.kyoto-u.ac.jp}
\affiliation[tmc]{organization={Frontier Research Center, Toyota Motor Corporation},
            addressline={543, Kirigahora, Nishihirose-cho},
            city={Toyota},
            postcode={470-0309},
            state={Aichi},
            country={JAPAN}}

\affiliation[kyoto-u]{organization={Graduate School of Informatics, Kyoto University},
            addressline={Yoshida-honmachi, Sakyo-ku},
            city={Kyoto city},
            postcode={606-8501},
            state={Kyoto},
            country={JAPAN}}
\cortext[cor]{Corresponding author}

\begin{abstract}
Image stitching acquires a wide field-of-view image from an image pair, and deep learning has broadened its applicability to highly underconstrained scenarios.
However, large parallax and exposure differences degrade geometric and photometric fidelity, and a validation metric for such fidelity is lacking.
We therefore introduce a novel formulation, Field-of-View Expansion (FoVE).
FoVE requires explicit visibility estimation and photometric consistency between inputs, so geometrically and photometrically faithful predictions can be obtained and evaluated.
To meet these requirements, we propose SimFoVEDS, a synthetic dataset of input/output pairs with photometric consistency and geometrically valid region masks.
We also propose FoVE-Former, an architecture that exploits these pairs for pixel-wise warping and efficient blending under highly underconstrained conditions.
Experiments on a challenging benchmark demonstrate the effectiveness of the proposed dataset and model.
Strong zero-shot performance on in-the-wild images highlights the practicality of FoVE.
The dataset and code are available at \url{https://toyotafrc.github.io/FoVE-Proj/}.

\end{abstract}


\end{frontmatter}

\section{Introduction}

Image stitching~\cite{10064053,wei2019survey} (\ImageStitching) is a technique for reconstructing a wide field of view (FoV) image from two or more input images. 
The extensive applications across panoramic imaging~\cite{brown2007automatic,zhang2015casual}, surveillance systems~\cite{du2014image}, and robotic vision~\cite{bu2016map2dfusion,yu2024nerf} suggest its fundamental role in computer vision techniques. 
Importantly, unlike recent novel view synthesis~\cite{mildenhall2020nerf,kerbl3Dgaussians}, image stitching does not require camera parameters, offering an easy-to-adopt solution for FoV expansion. 
The improved robustness and accuracy of recent 
learning-based methods~\cite{udis,udis2,vfisnet}
promise various opportunities for adoption in challenging scenarios.

\begin{figure*}[t!]
\begin{center}
\begin{tikzpicture}
    \node[anchor=south west,inner sep=0] (image) at (0,0) {\includegraphics[width=\textwidth]{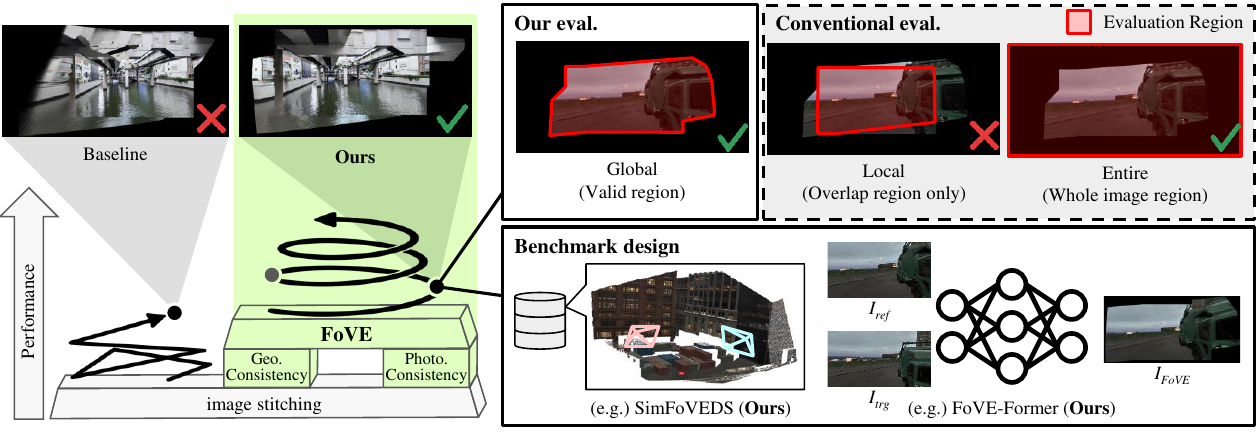}};
    \begin{scope}[x={(image.south east)}, y={(image.north west)}]
        \node[font=\footnotesize] at (0.132, 0.641) {\cite{udis2}};           %
        \node[font=\footnotesize] at (0.746, 0.604) {\cite{zaragoza13,Lin2012Aligning}}; %
        \node[font=\footnotesize] at (0.928, 0.599) {\cite{kweon2023pixel}}; %
    \end{scope}
    \end{tikzpicture}
        \caption{The diagram illustrates our proposal, FoVE, a framework built on image stitching that drives continuous model improvement through strict evaluation 
        for the global and/or entire regions of the reconstructed image.
        By incorporating photometric and geometric consistency into the formulation, the improvement cycle ultimately guides the model toward robust performance in real-world settings. 
        The top-left stitched images demonstrate the strong zero-shot capability of our approach, compared with another \SOTA method~\cite{udis2}, which is achieved by the proposed dataset (SimFoVEDS) and model (FoVE-Former).
        }\label{fig:teaser}
    \end{center}
\vspace{-2em}
\end{figure*}

Despite continuous progress, even current state-of-the-art methods still struggle to handle challenging real-world scenes~\cite{wei2019survey,wang2020review,dsfn}.
We argue that this gap between reported progress and real-world performance is attributable to the evaluation methodology, not solely to model design or input modality.
In the existing literature, quantitative evaluation is typically split into two subtasks,
\textit{alignment} and \textit{blending}.

In the alignment subtask, the deformation of the projecting images is evaluated via errors in keypoint-distance~\cite{zaragoza13,Jia2021LPC} or luminance~\cite{Liao2020SinglePerspective,Lin2012Aligning,udis}.
Owing to the pairwise nature of the metrics, the evaluation focuses only on overlapping regions\footnote{
The study by Nie et al.~\cite{vfisnet} is excluded here, as it targets stitching images cropped from a single image, where parallax, exposure difference, and related challenges are excluded from the problem settings. 
} between the stitched images, and ignores
the consistency of non-overlapping regions 
(See \emph{Local} at the \emph{conventional eval.} in Fig.~\ref{fig:teaser}).
As the purpose of \ImageStitching is to expand the FoV,
the consistency of non-overlapping regions should also be considered.
In addition, current metrics also ignore 
the geometric fidelity of the 3D structure, 
such as occlusion, which is particularly prominent 
under large parallax.
In real-world applications such as robot vision, 
awareness of such geometric properties is essential.

The blending subtask, on the other hand, 
assesses the naturalness of the pixel colors 
through quantitative user studies~\cite{udis,zhang2015casual} or 
no-reference image quality assessment (NR-IQA)~\cite{Xie2024SRStitcher,kim_wacv2024,kweon2023pixel}, such as black-box evaluations using data-driven estimation models.
The former lacks objectivity, scalability, and reproducibility;
the latter lacks reliability, as
it only assesses the perceptual naturalness of the output while ignoring its relationship with the input images, and thus can be hacked by simply returning a reference image without performing stitching.

In summary, current evaluation schemes are either local and quantitative
or global and qualitative.
Furthermore, they lack real-world fidelity
in geometry and photometry.
Tuning models to such suboptimal evaluation schemes 
hinders improvement and real-world application 
of \ImageStitching methods.
A comprehensive task formulation
that enables global, quantitative, and 3D-grounded evaluation
is thus necessary for continuous improvement 
and for achieving abilities beyond \ImageStitching. %

\begin{figure*}[t!]
\begin{center}
\includegraphics[width=\textwidth]{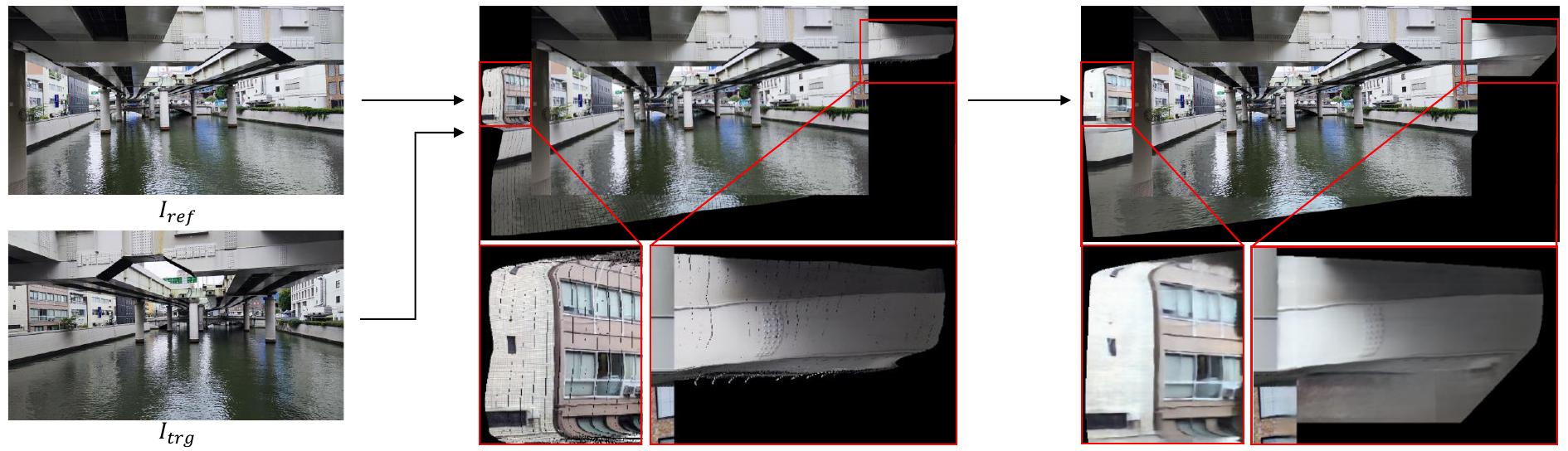}\\
    \vspace{-0.5em}
    \makebox[\textwidth][c]{%
      \begin{footnotesize}
        \parbox{0.21\textwidth}{\centering Inputs}%
        \parbox{0.50\textwidth}{\centering FoVE-Former (FP)}%
        \parbox{0.29\textwidth}{\centering FoVE-Former (PC)}%
      \end{footnotesize}
    }\\
    \caption{Given input (reference and target) images, our proposed FoVE-Former performs two complementary tasks:
    (1) \emph{fidelity-preserving} prediction of sparse pixel representations (FP task), and
    (2) \emph{pixel completion} prediction for dense output (PC task).
    }
    \label{fig:input-output-wild}
\end{center}
\vspace{-1em}
\end{figure*}

In this work, we propose Field-of-View Expansion (FoVE), a novel task-and-evaluation scheme that 
offers a quantitative evaluation using the global and/or entire~\cite{kweon2023pixel} (union of the global and invalid, non-colorized) region of the FoV expanded images (Fig.~\ref{fig:teaser}).
By defining geometric and photometric consistency as desired properties, we achieve fidelity evaluation for both terms.
In addition, our proposed complementary task design quantifies photometric and geometric fidelity for both sparsely colorized images under discretization and densely interpolated images (Fig.~\ref{fig:input-output-wild}).

To enable the FoVE study, we introduce a new dataset and a learning-based model: SimFoVEDS and FoVE-Former. 
SimFoVEDS, a novel synthetic dataset with geometric variables (depth and camera parameters), allows for fidelity evaluation on the basis of ground truth (\GroundTruth) in challenging situations.
In contrast to previous work~\cite{kweon2023pixel},
the dataset is constructed on an almost 10 times larger scale and guarantees exposure difference and occlusion,
simulating various real-world difficulties.
FoVE-Former, a model built on a large-scale pre-trained backbone~\cite{oquab2023dinov2} for FoVE settings, serves as a strong baseline by tackling conventional difficulties in \ImageStitching while offering a suitable design for both the FP and PC tasks.

Comprehensive experiments on FoVE tasks demonstrate
the effectiveness of our proposed model compared with the existing \ImageStitching methods. 
Furthermore, we demonstrate that FoVE-Former, trained and tested on {SimFoVEDS}, exhibits strong zero-shot capability in real-world domains 
characterized by large parallax and exposure differences.

In short, the contributions of this study are as follows:

\begin{itemize}
    \item We introduce \textbf{F}ield \textbf{o}f \textbf{V}iew \textbf{E}xpansion (\textbf{FoVE}), a novel formulation of the FoV expansion that offers strict evaluation on the basis of \textbf{geometric and photometric consistency}.
    \item We provide a synthetic dataset and novel model, \textbf{SimFoVEDS}, a dataset that enables \textbf{\GroundTruth-guided study}, and \textbf{FoVE-Former}, a baseline model for the \textbf{FoVE formulation}.
    \item We demonstrate that our proposal provides \textbf{a strong zero-shot capability} in real-world domains, and the benefit of \textbf{fidelity-oriented study for the purpose of FoV expansion} to address these domains.
\end{itemize}

\section{Related Work}

\begin{figure}[ht]
\begin{center}
\subfloat[Geometric: the occluded \emph{Road} (dashed red line) is correctly excluded from the output.]{\includegraphics[width=0.47\textwidth]{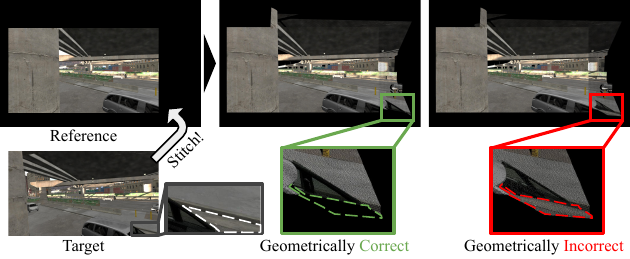}\label{fig:geo_cons}}
\\
\vspace{.6em}
\subfloat[Photometric: the \GroundTruth follows the observed luminance; either consistent condition (\emph{Dark-Dark} or \emph{Light-Light}) is a valid ground truth.]{\includegraphics[width=0.47\textwidth]{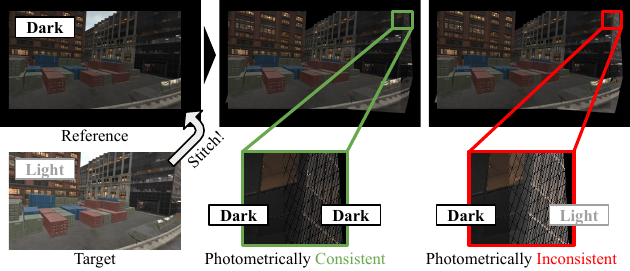}\label{fig:photo_cons}}\\\vspace{0.em}
\caption{Comparison of fidelity-oriented evaluation with previous one~\cite{kweon2023pixel}, from (a) geometric and (b) photometric perspectives.}\label{fig:consistencies}
\end{center}
\vspace{-1em}
\end{figure}

\subsection{Formulation of Image Stitching Revisited}\label{subsec:rel_work_metric}   
The formulation of \ImageStitching is defined as ``using two or more input images to reconstruct the stitched image.''
Although the formulation is simple, 
studies of \ImageStitching have regularly struggled with algorithm evaluation in a global and quantitative manner.
We attribute this to a lack of proper evaluation, particularly evaluation with \GroundTruth, as providing \GroundTruth in the real world is difficult.
Indeed, 
early studies relied on subjective evaluation~\cite{Peleg2000Mosaicing,Brown2003Recognising}.
Subsequent studies have achieved quantitative evaluation by dividing the stitching process into subtasks.
Despite these efforts, evaluation without \GroundTruth has still struggled with quantification on the basis of the global region of the reconstructed image.

In contrast, Kweon et al.~\cite{kweon2023pixel} introduced a \GroundTruth-based evaluation using a synthetic data generation pipeline.
Controlled luminance and camera extrinsic parameters easily provide a reliable \GroundTruth, enabling quantitative evaluation using the entire region on the basis of the reconstructed image.
However, the evaluation has notable limitations in terms of geometric and photometric strictness. 
The first is the lack of visible/invisible region awareness.
Given a pair of images with occlusion, the output is expected to occlude the invisible region adequately (Fig.~\ref{fig:consistencies}~(a)).
Nevertheless, the evaluation of such 3D structural correctness is not addressed in the work.
Second, the paper does not discuss luminance differences between inputs, leaving no guarantee that the exposure of the reconstructed image exactly follows the observed conditions (Fig.~\ref{fig:consistencies}~(b)).
Therefore, it is difficult to validate how the luminance of the reconstruction is rectified on the basis of a uniquely defined \GroundTruth.
With respect to real-world practicality, we emphasize the need for a fidelity-oriented study that addresses these issues.

To address this challenge, we define the desired property and metrics to achieve a fidelity-oriented study. 
Then, we demonstrate the methodology for constructing the benchmark dataset, and a starter model of the study that makes this scheme plausible.

\subsection{Reliable Ground Truth Construction}\label{subsec:rel_work_dataset}
Acquisition of reliable input and \GroundTruth pairs in the real world is challenging owing to parallax, motion, exposure variations, occlusions, and camera miscalibration. 
Consequently, various studies either avoided constructing explicit \GroundTruth~\cite{zaragoza13,Lin2012Aligning,udis,udis2,dsfn,Jia2023PixelWiseAlignment} or instead generated pseudo \GroundTruth through alternative means.  
Such pseudo \GroundTruth is commonly obtained by (1) using the outputs of existing stitching algorithms~\cite{Dai2021EdgeguidedCN,li2019cross}, or (2) applying global homography to cropped real images~\cite{vfisnet}.
However, (1) dependency on the quality of the method's capability and (2) disregard of parallax and exposure shifts cause failures under real-world difficulties~\cite{song2022weakly}.
Note that the datasets for panoramic stitching are not aligned with our research scope because they assume only pure-rotational cases~\cite{lai2020video,song2022weakly}.

An alternative way to acquire \GroundTruth is through simulation. 
As the simulation provides controllability of the environment, paired images and reliable geometric parameters are also easily obtained~\cite{kweon2023pixel}. 
Beyond that work, we include more diverse situations that enable tests in challenging scenes with exposure-induced brightness discrepancies and occlusions.

ACDIS~\cite{zhang2025acdis} provides the first benchmark for stitching under adverse conditions (low light, haze, and underwater scenes).
Their benchmark follows the conventional \GroundTruth-free protocol and measures tolerance to photometric degradation of the input.
By contrast, SimFoVEDS constructs dense, pixel-wise \GroundTruth over the entire expanded FoV, enabling \GroundTruth-based evaluation of geometric and photometric fidelity.

Note that constructing a high-fidelity dataset tailored for FoVE holds promise for further exploration of new deep learning-based studies.
Those learning-based strategies have regularly chosen the self-supervised~\cite{vfisnet, Nie2022EdgePreserved} or unsupervised~\cite{udis, udis2, Jia2023PixelWiseAlignment} strategies, but the supervised strategy can be selected by using our proposed dataset.

\subsection{Design for Image Stitching Models}\label{subsec:rel_work_model}
Traditionally, \ImageStitching is tackled \emph{hierarchically}, from a task-design level (alignment-to-blending) to a feature-handling level (e.g., global-to-local, coarse-to-fine, etc.).
Early success was shown by alignment-first methods: 
direct methods~\cite{Peleg2000Mosaicing, Levin2004GradientStitching, Uyttendaele2001GhostingRemoval},
or handcrafted-feature-based (SIFT, ORB, etc.) methods~\cite{dual_homo_warp, Lee2020WarpingResidual, Jia2021LPC, Lin2012Aligning, Herrmann2018OCIS, Zhang2014ParallaxStitching,stitch_orb} bridge the subsequent blending subtask. 
Thus, rather than just relying on global image deformation~\cite{Brown2003Recognising,detone2016deep}, using or combining with local representations (local homography~\cite{Nie2022EdgePreserved,Tang2024MGHE-Net}, mesh warp~\cite{zaragoza13, Liao2020SinglePerspective}, TPS transformations~\cite{Xue2023ElasticWarping,li2017parallax}) has further
improved the alignment, leading to better blending consequently.
Most recently, OBJ-GSP~\cite{cai2025objgsp} advanced this structure-preserving line by extracting object contours with a large-scale segmentation model and constraining triangular-mesh warps to preserve object-level shapes, together with a large real-image benchmark.
Such semantic priors improve the naturalness of the warp within the conventional overlap-centric formulation.
However, their formulation neither defines nor supervises the fidelity of the entire expanded region, including non-overlapping areas. This fidelity is the focus of FoVE.
Despite its progress, achieving robustness and accuracy for challenging scenes, such as those with wide baselines, large parallaxes, and textureless regions, remains difficult~\cite{udis, udis2, vfisnet}.

In contrast, deep learning-based methods~\cite{udis, udis2, vfisnet, kim_wacv2024, kweon2023pixel, Nie2022EdgePreserved, Tang2024MGHE-Net, Xie2024SRStitcher, Jia2023PixelWiseAlignment} have shown promising ability in handling such difficulties by using pre-learned knowledge rather than depending on handcrafted features and geometric priors. 
Notably, some methods realize pixel-wise alignment~\cite{kweon2023pixel, Jia2023PixelWiseAlignment}.
While these approaches still rely on \emph{soft} task-specific assumptions such as smoothness or global initialization, they offer better performance than traditional parametric models.

In the most recent work, transformer-based architectures~\cite{NIPS2017_3f5ee243} have demonstrated strong performance in \ImageStitching~\cite{Tang2024MGHE-Net} by exploiting global receptive fields.
To further enhance this capability, we adopt a coarse-to-fine strategy that compensates for transformers' limited local sensitivity by incorporating CNNs, which are effective in modeling localized features.
In fact, this strategy aligns with a promising practice for \ImageStitching that combines ``coarse'' global alignment with ``fine'' local refinement.
Therefore, we base our model on RoMa~\cite{edstedt2023roma}, a successful dense feature matching framework that combines global matching via transformer modules~\cite{oquab2023dinov2} and local refinement via CNN module~\cite{DBLP:journals/corr/SimonyanZ14a}.
The additional modifications we applied to the proposed model are as follows:

\noindent \textbf{Computational Bottleneck.}  
Despite their strong potential, transformer-based models have considerable computational cost~\cite{xu2023fdvit,chang2023making}.
Our proposed parallelization for both alignment and blending is 
expected to
transfer the learned knowledge from alignment to blending
while maintaining computational efficiency.
To the best of our knowledge, this is the first work to adopt such parallelized processing and encoder-sharing strategies for \ImageStitching.

\noindent \textbf{Regions with Occlusion Handling.}  
Prior approaches~\cite{udis,udis2,Zhang2014ParallaxStitching,Xie2024SRStitcher,kweon2023pixel} address occlusions only in overlapping regions, and only in the blending phase, to avoid \emph{ghosting}. By contrast, occlusions in non-overlapping regions were typically ignored because of the lack of \GroundTruth.
Our method explicitly models occlusions across the entire image within the alignment phase.  
To achieve this, we use geometry-consistent \GroundTruth and the module that corrects structural inconsistencies via pixel-wise warping.

\noindent \textbf{Photometric Correction.}  
Traditional blending~\cite{udis,udis2,kim_wacv2024,kweon2023pixel,Peleg2000Mosaicing,Brown2003Recognising} aimed at seamless boundaries but did not ensure real-world photometric fidelity across expanded regions.
Following the fidelity-oriented concept of FoVE, our method maintains the exposure of the reference image and adaptively adjusts the target image to achieve physical realism across the globally reconstructed image.

\noindent \textbf{Pixel Completion.}  
In \ImageStitching, subtasks similar to what we refer to as pixel completion (\emph{PC} in Fig.~\ref{fig:input-output-wild}) have traditionally been handled either as rectangling irregular boundaries~\cite{Xie2024SRStitcher,Nie_2022_CVPR} or as filling sparsely missing pixels~\cite{kweon2023pixel}.
These approaches are typically achieved by adopting probabilistic methods to favor perceptual quality.
However, perceptual-oriented strategies, known for their trade-off with distortion minimization, often fail to preserve signal fidelity in image modeling~\cite{ma2024correcting,yue2023resshift,blau2018perception,blau20182018}.
This nature is unsuitable for a requirement from FoVE.
To address this issue, we use our proposed \GroundTruth and provide it with a deterministic method to prioritize distortion minimization~\cite{blau2018perception}.
This design enables direct regression of the missing pixels without relying on strong probabilistic priors, effectively achieving pixel completion.
To further support reconstruction in sparse areas, we incorporate a deformable convolution module~\cite{dai2017deformable,wang2023internimage}.

\section{Formulation of FoVE: Field-of-View Expansion}\label{sec:fove}
\subsection{Desired Input/Output Design}
FoVE is formulated by using the reference $I_{ref}$ and target images $I_{trg}$ to reconstruct the FoV expanded image $\hat{I}_{FoVE}$. 
To achieve fidelity-oriented evaluation, we further define the consistency requirements for the geometric and photometric aspects.
The expanded image is required to have the following properties:
\begin{itemize}
    \item \textbf{Geometric Consistency:} The output is only colorized on geometrically valid pixels; otherwise, it is not (Fig.~\ref{fig:consistencies}~(a)).
    \item \textbf{Photometric Consistency:} The output is photometrically consistent with the reference image (Fig.~\ref{fig:consistencies}~(b)).
\end{itemize}

\noindent 
Unlike the previous scheme~\cite{kweon2023pixel}, the definitions require the output image to (1) be aware of the 3D structure correctly and (2) ensure that its luminance exactly follows the observations on $I_{ref}$.
Moreover, as the area to be colorized and the luminance correspond uniquely to the inputs, we can define the \GroundTruth for the reconstruction uniquely.
Thus, a fidelity-oriented study on the fully reconstructed image is achieved.
These strict requirements fully apply to the FP task defined below; the complementary PC task deliberately relaxes geometric uniqueness inside the convex hull of the FP mask (Sec.~\ref{subsec:task}).

Note that the geometrically valid region is efficiently obtained by the consistency check via 2D-3D and 3D-2D mappings, provided the geometric parameters.
However, because of the nature of discretization, this procedure poses the technical difficulty that geometrically valid images become \emph{sparsely} colorized (see $I_{FP}$ in Fig.~\ref{fig:convex}).
This property is unsuitable for the context of the \ImageStitching study, where the sparse or invalid region is preferred to be interpolated smoothly for practicality~\cite{kweon2023pixel,Nie_2022_CVPR}.
To address this issue, we propose complementary tasks for FoVE.

\subsection{Fidelity-Preserving and Pixel Completion Tasks}\label{subsec:task}
We propose two types of FoVE tasks that facilitate fidelity-oriented studies and obtain downstream-oriented FoV expansion by dense interpolation (Fig.~\ref{fig:input-output-wild}).

\begin{itemize}
    \item \textbf{Fidelity-Preserving task (FP task)}: Reconstruction restricted to geometrically valid pixels visible in at least one input image. This produces a physically faithful but potentially sparse result.
    \item \textbf{Pixel Completion task (PC task)}: Reconstruction with sparse area completion bounded by valid available pixels, offering spatial continuity.
\end{itemize}

\begin{figure}[t!]
\begin{center}
\includegraphics[width=0.47\textwidth]{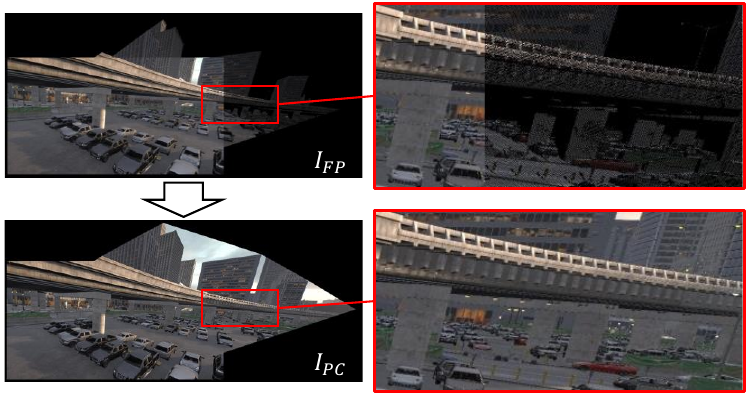}
\caption{Desired outputs of FoVE-FP (top) and FoVE-PC (bottom). Although the FP output $I_{FP}$ is faithful but sparse, the PC output $I_{PC}$ fills in unobserved regions and offers smoother reconstruction.}\label{fig:convex}
\end{center}
\vspace{-2em}
\end{figure}

\noindent Here, the boundary for the completion (PC) task is intended to be obtained by the convex hull of the sparse FP mask.
Thus, the \GroundTruth of the FP task $I_{FP}$, which is sparsely colorized, provides that of the PC task $I_{PC}$ in a cascading manner (Fig.~\ref{fig:convex}).

It can be emphasized that the required output of both FoVE tasks is still photometrically and geometrically consistent, except for the interpolated region in the PC task. 
In particular, the PC task can be rephrased as a \emph{partially relaxed} variant of the geometric validation by \emph{partially tolerating} the ill-posedness for task definition.
By providing these complementary tasks, our proposed FoVE enables fidelity validation and downstream applications that require natural, dense, and smoothly colorized images under the visibility constraint.

\subsection{Region-aware Evaluation}\label{subsec:metric}
In the \ImageStitching evaluation, we reviewed three types of region design: local~\cite{Liao2020SinglePerspective,Lin2012Aligning,zaragoza13,Jia2021LPC}, which is the most popular but insufficient for probing FoV expansion performance; global, which evaluates the reconstruction only on the colorized region; and entire, which was introduced by Kweon et al.~\cite{kweon2023pixel} and evaluates the reconstruction including geometrically invalid regions.
Following this classification, we propose using two metrics aligned with each metric's strength for FoVE: the GeoMask Metric to evaluate globally and Marginally Cropped Metric to assess the reconstruction on the basis of the entire region without losing the ``global'' reconstruction capability test.

\begin{figure}[t!]
\begin{center}
    \includegraphics[width=\linewidth, trim=0 10 0 0, clip]{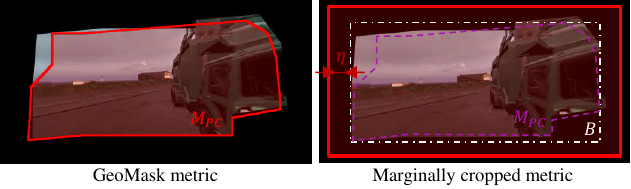}
    \\\vspace{-0.6em}
    \makebox[\linewidth][c]{%
      \begin{footnotesize}
        \parbox{0.5\linewidth}{\centering GeoMask Metric}%
        \parbox{0.5\linewidth}{\centering Marginally Cropped Metric}%
      \end{footnotesize}
    }\\\vspace{-0.5em}
    \caption{Proposed region-aware metrics for FoVE tasks. 
    The red translucent area indicates the evaluation area. 
    In the Marginally Cropped Metric, the region for evaluation is provided by the following steps: (1) obtain the boundary of the mask (dash, purple); (2) create the rectangle $B$ (dash-dot, white), which tightly encloses $M_{PC}$; (3) expand the rectangle following the $\eta$ parameters (solid, red).
    }
    \label{fig:metrics}
\end{center}
\vspace{-1em}
\end{figure}

\begin{figure}[t!]
\begin{center}
    \includegraphics[width=\linewidth]{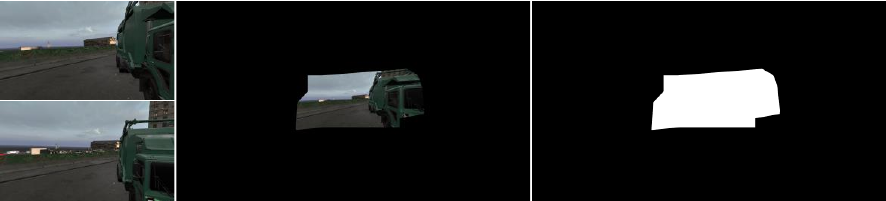}
    \\\vspace{-0.5em}
    \makebox[\linewidth][c]{%
      \begin{footnotesize}
        \parbox{0.19\linewidth}{\centering Inputs}%
        \parbox{0.41\linewidth}{\centering $I_{PC}$}%
        \parbox{0.40\linewidth}{\centering $M_{PC}$}%
      \end{footnotesize}
    }\\\vspace{-0.5em}
    \caption{Construction of $M_{PC}$ and $I_{PC}$. From the inputs (left), the valid-pixel mask $M_{GT}$ is computed via depth consistency (Sec.~\ref{sec:geo_con}). Its convex hull gives $M_{PC}$ (right), and the \GroundTruth image $I_{PC} = I_{src} \odot M_{PC}$ (middle) retains only the pixels within this hull.}
    \label{fig:mask_procedure}
\end{center}
\vspace{-2em}
\end{figure}

\noindent \textbf{GeoMask Metric}. 
The GeoMask Metric is a \emph{global} quantification metric that focuses on the geometrically valid region (Fig.~\ref{fig:metrics}, left).
Building on the conventional metric $\lambda (X, \hat{X})$, where \GroundTruth is $X$ and its prediction is $\hat{X}$, the formulation is provided as follows:

\begin{equation}
    \text{GeoMask-}\lambda = \lambda\left(I_{FoVE} [M_{y}],\, \hat{I}_{FoVE} [M_{y}]\right),
\end{equation}

\noindent where $y \in \{\text{FP}, \text{PC}\}$ indicates the evaluation mode corresponding to the tasks (Sec.~\ref{subsec:task}), and the bracket notation $X[M]$ denotes the subset extraction of the pixels on $X$ where the binary mask $M$ evaluates to \texttt{True}. 
This operation restricts the computation to the task-defined valid region of each pair.
Here, the mask $M_{PC}$ is created by the \GroundTruth reconstruction $I_{PC}$ (Fig.~\ref{fig:mask_procedure}).
In our experiments, only the PSNR is chosen as $\lambda$, i.e., GeoMask-PSNR is applied.

\noindent \textbf{Marginally Cropped Metric}. 
Although GeoMask-$\lambda$ faithfully measures accuracy within known visible regions, it does not penalize mispredictions outside the $M_{y}$, i.e., all geometrically invalid regions around the colorized part. 
However, the lack of a proper \emph{margin} to restrict the evaluative field poses a risk for under/over-estimation~\cite{kweon2023pixel}, especially if the size of the invalid region is more dominant than the reconstructed one.
To address this, we introduce Marginally Cropped Metric, a parametrized metric that defines an evaluative region \emph{entirely} by adaptive cropping. 

Given a metric $\lambda$ and a predefined margin factor $\eta$, scores on the cropped region $c\lambda@\eta$ are obtained as follows:
\begin{align}
\text{c}\lambda@\eta = \lambda(
  & f_{MC}(I_{FoVE} \odot M_{y}, B | \eta), \; f_{MC}(\hat{I}_{FoVE}, B | \eta) )
\end{align}

\noindent where
$\odot$ is the Hadamard product; 
$f_{MC} (X, B | \eta )$ is a margin-and-cropping operation on an image tensor $X$, defined by the bounding box $B$ that tightly encloses the convex hull of $M_{y}$ and the margin factor $\eta$
(Fig.~\ref{fig:metrics}, right).
By introducing this heuristic (the choice of $\eta$), the metric adequately penalizes the misalignment for prediction while preserving the global reconstruction region.
We adopted $\eta = 20\%$ in all our experiments, but it should be designed according to the dataset and/or purpose.

\begin{figure*}[t!]
\begin{center}
    \begin{tikzpicture}
      \node[anchor=south west, inner sep=0] (img) at (0,0)
        {\includegraphics[width=\linewidth]{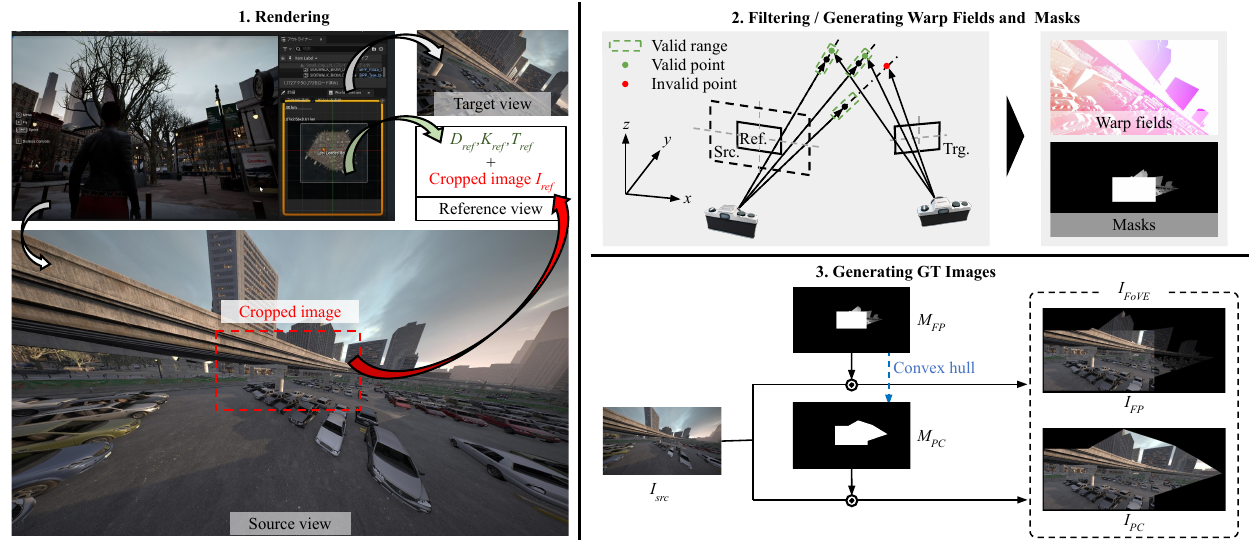}};
      \begin{scope}[x={(img.south east)}, y={(img.north west)}]
        \node[font=\scriptsize, fill=white, inner sep=1pt] at (0.545, 0.66) {$T_{src} = T_{ref}$};
      \end{scope}
    \end{tikzpicture}
    \vspace{-2em}
    \caption{Procedures for SimFoVEDS construction.
    Step 1: Randomly arranged RGBD images are sampled with camera parameters.
    Step 2: The depth map-based filtering selects geometrically valid pairs and creates the corresponding binary mask.
    Step 3: The \GroundTruth image is constructed on the basis of the valid mask and convex-hull post-process.
    Note that the reference and source cameras share the same extrinsics ($T_{src} = T_{ref}$), and thus the setup contains only two independent viewpoints (Sec.~\ref{subsubsec:rendering}).
    }
    \label{fig:dataset_gen_process}
\end{center}
\vspace{-2em}
\end{figure*}

\section{SimFoVEDS: Synthetic Dataset for FoVE Study}

In FoVE, a tailored \GroundTruth is needed to evaluate the geometric and photometric fidelity.
This requirement poses difficulties in real data-based construction owing to the challenges of (1) acquiring a dense and accurate depth map for geometric fidelity~\cite{depth_anything_v2}, and (2) keeping the brightness discrepancies smaller between the reference and \GroundTruth for photometric fidelity.

To address these challenges, we construct SimFoVEDS, a large-scale dataset created by synthetic data engines~\cite{unrealengine}.
The dataset ensures high-fidelity input/output pairs with respect to the photometric and geometric terms using a multi-camera setup (Sec.~\ref{subsubsec:rendering}), geometry-guided pair verification (Sec.~\ref{sec:geo_con}), and \GroundTruth construction (Sec.~\ref{subsubsec:vis_mask}).
Here, we illustrate the overview (Fig.~\ref{fig:dataset_gen_process}) and describe the following procedures.

\subsection{Multi-Camera Setup for Photometric Consistency}\label{subsubsec:rendering}
The environment is simulated by three pinhole camera setups: reference, target, and source (wide FoV camera)\footnote{We denote $I_{src}$ and $I_{FoVE}$ separately to clarify that the former is a raw image to render the \GroundTruth image, and the latter is for either/both types of \GroundTruth~($I_{FP}$ and/or $I_{PC}$).}. 
Each camera $i \in \{ref, trg, src\}$ provides an RGB image $I_{i}$, depth map $D_{i} \in \mathbb{R}^{h_{i} \times w_{i}}$, intrinsics $K_{i} \in \mathbb{R}^{3 \times 3}$, and world-to-camera extrinsics $T_{i} \in \mathbb{R}^{4 \times 4}$.
Importantly, the setup involves three camera configurations but only two independent viewpoints.
The source camera and the reference camera share identical extrinsics $T_{ref}$ and observe the scene from the same position and orientation.
They differ only in intrinsics, where the principal point of the source camera is shifted outward to cover the expanded FoV (Sec.~\ref{subsec:config_details}).
Only the target camera observes the scene from an independently displaced pose $T_{trg}$.
As $I_{ref}$ serves as a \emph{base-plane} to predict $I_{FoVE}$, it is not rendered directly but obtained by center cropping $I_{src}$ (Step 1, Fig.~\ref{fig:dataset_gen_process}).
This process eliminates exposure-induced discrepancies between $I_{ref}$ and $I_{FoVE}$, thus ensuring photometric consistency.
The input camera pairs with various extrinsics (but shared, fixed intrinsics; Sec.~\ref{subsec:config_details}) render images randomly, and the consequent processes keep only valid pairs. 

\subsection{Image Pair Verification for Geometric Consistency}\label{sec:geo_con}
As the pairs are randomly sampled, additional post-processing is needed to enable stitching while maintaining geometric validity.
To achieve this, the rendered pairs are filtered to satisfy the following conditions: inputs $I_{ref}$ and $I_{trg}$ share a visible region; the output encompasses the union of the inputs.
The former is rooted in a conventional assumption in \ImageStitching, and the latter eliminates the ill-posedness whereby the inputs provide an insufficient query for the reconstruction.
The constraint is enforced through depth-map consistency across the three cameras. 

After the valid pair is obtained, the corresponding visible/invisible binary mask $M_{GT} \in \mathbb{R}^{h_{src} \times w_{src}}$ is created to define a region that can be rebuilt by the input (denoted as~\emph{Masks} in Step~2, Fig.~\ref{fig:dataset_gen_process}). 
The mask is provided by the comparison between the tolerance $\delta$ and the absolute relative error $\Delta D$ of the depth as:

\begin{equation}
\Delta D = \dfrac{1}{D_{FoVE}} |\hat{D}_{FoVE} - D_{FoVE}|,
\end{equation}

\noindent where $\hat{D}_{FoVE}$ is a projected-and-reprojected depth map from $D_{trg}$ to the $FoVE$ image grid.
This comparison, with $\delta = 0.05$ in our construction, yields the target-side valid mask $M_{trg}$.
Concretely, $\hat{D}_{FoVE}$ is obtained by the following chain.
A target pixel $\mathbf{p}_{trg}$ (with homogeneous form $\overline{\mathbf{p}}_{trg}$) is back-projected to a 3D point through its depth and reprojected onto the expanded-FoV image plane as
\begin{gather}
\mathbf{p}_{FoVE} = \frac{1}{Z_{FoVE}} K'_{FoVE}\, T_{ref}\, T_{trg}^{-1}\, D_{trg}(\mathbf{p}_{trg})\, K_{trg}^{-1}\, \overline{\mathbf{p}}_{trg},
\label{eq:reproj}
\end{gather}
where $Z_{FoVE}$ is the depth of the transformed point in the expanded-FoV camera frame, points are lifted to homogeneous coordinates when transformed, and $K'_{FoVE}$ excludes the third row of the intrinsic matrix $K_{FoVE}$ of the expanded-FoV (source) camera.
Collecting $Z_{FoVE}$ at each destination yields $\hat{D}_{FoVE}$.
The mask $M_{GT}$ is then the logical OR of $M_{trg}$ and the reference footprint $M_{ref}$, i.e., the central crop area of the source image plane occupied by $I_{ref}$ ($1920 \times 1080$ pixels).
A rendered pair is discarded if (1) $M_{ref}$ and $M_{trg}$ share no region, (2) any valid target point projects outside the expanded-FoV image domain, or (3) any transformed point has non-positive depth.
Supported by this mask and the premise of $ (I_{ref} \cup I_{trg}) \subset I_{FoVE}$, the geometric requirements of FoVE are satisfied.

Notably, the proposed strategy does not impose that all pairs for $I_{ref}$ are expanded by $I_{trg}$.
Thus, if no post-process is appended, algorithms inevitably access the pair for which no more FoV expansion is needed.
We anticipate that these \emph{edge-cases} will be helpful for future advances in this study and the relevant field. 

\subsection{Task-Oriented Ground Truth Construction}
\label{subsubsec:vis_mask}
\GroundTruth images with valid region awareness can be constructed after creating the mask $M_{GT}$.
As FoVE consists of complementary tasks, the strictness-oriented FP and the completion-oriented PC, the dataset should offer the two modalities of \GroundTruth.
Thus, we provide two types of \GroundTruth images: the FP-GT $I_{FP}$ for the FP task and PC-GT $I_{PC}$ for the PC task. 
These are naively obtained by multiplying the task-oriented masks $M_{FP}$ and $M_{PC}$ with $I_{src}$, as follows: 
\begin{equation}
I_{FP} = I_{src} \odot M_{FP}, \quad
I_{PC} = I_{src} \odot M_{PC}, 
\end{equation}

\noindent where $M_{FP}$ is exactly the same as $M_{GT}$, and $M_{PC}$ is the convex-hull mask of the $M_{GT}$.
The subtraction masks $M'_{FP} = M_{FP} - M_{ref}$ and $M'_{PC} = M_{PC} - M_{ref}$ isolate the non-reference regions and are used in the losses of Sec.~\ref{subsec:training}.

\noindent \textbf{Dense-Warp Construction.}
The \GroundTruth dense warp field used for supervision (Sec.~\ref{subsec:training}) is computed analytically from the rendered depth and camera parameters as
\begin{gather}
\mathcal{W}_{trg \to FoVE}(\mathbf{x}) = \varPi_{FoVE} \left( T_{ref}\, T_{trg}^{-1}\, \varPi_{trg}^{-1} (\mathbf{x}) \right),
\label{eq:warp_trg_to_gt}
\end{gather}
where $\mathbf{x}$ is a pixel coordinate in $I_{trg}$, $\varPi_{trg}^{-1}$ back-projects it to a 3D point using the intrinsics $K_{trg}$ and depth $D_{trg}(\mathbf{x})$, and $\varPi_{FoVE}$ projects the transformed point onto the expanded-FoV image plane.
The corresponding \GroundTruth confidence $M_{trg \to FoVE}$ assigns 1 to target pixels whose reprojection is depth-consistent under the tolerance $\delta$ (Sec.~\ref{sec:geo_con}) and 0 otherwise, discarding occluded, extrapolated, or geometrically inconsistent correspondences.
As Eq.~(\ref{eq:warp_trg_to_gt}) relies only on the simulator depth and camera parameters, the warp is defined for every target pixel, including pixels that have no counterpart in $I_{ref}$.

\subsection{Configuration Details}\label{subsec:config_details}
SimFoVEDS is rendered with the City Sample environment of Unreal Engine 5~\cite{unrealengine}, which covers a $1.95\,[\mathrm{km}^2]$ urban area.
The dataset consists of 50{,}000 sets of posed RGBD images ($1920 \times 1080$ for inputs and $7424 \times 4176$ for the output resolution), valid region masks, and camera intrinsics.
Following traditional \ImageStitching, the intrinsics of the input cameras are designed to be shared.
The reference (and source) camera centers are uniformly sampled within the environment at heights of $[0, 10]$ [m], with roll and pitch drawn from $[-5, 5]$ [$^\circ$] and yaw from $[-180, 180]$ [$^\circ$].
The target pose is defined relative to the reference pose, with translations $\Delta x, \Delta y \in [-1.5, 1.5]$ [m] and $\Delta z \in [-1.0, 1.0]$ [m], and relative rotations within $[-5, 5]$ [$^\circ$].
To include a wide variety of challenging, large-parallax scenes, we allow a maximum horizontal baseline of $\sqrt{1.5^2 + 1.5^2} \approx 2.12$ [m], which falls between the ``wide'' (1.6 [m]) and ``very wide'' (2.4 [m]) categories~\cite{wei2019survey,flynn2016deepstereo} and introduces strong parallax and occlusions.
The input cameras use the pinhole intrinsics $(f_x, f_y, c_x, c_y) = (960, 960, 960, 540)$, and the source (expanded-FoV) camera uses $(960, 960, 3712, 2088)$, whose principal point is shifted outward to cover the expanded FoV.

\section{FoVE-Former: Baseline Model for FoVE}\label{sec:fove_former}
\begin{figure*}[t!]
    \centering
        \begin{tikzpicture}
      \node[anchor=south west, inner sep=0] (img) at (0,0)
        {\includegraphics[width=\textwidth, trim=0 0 0 0, clip]{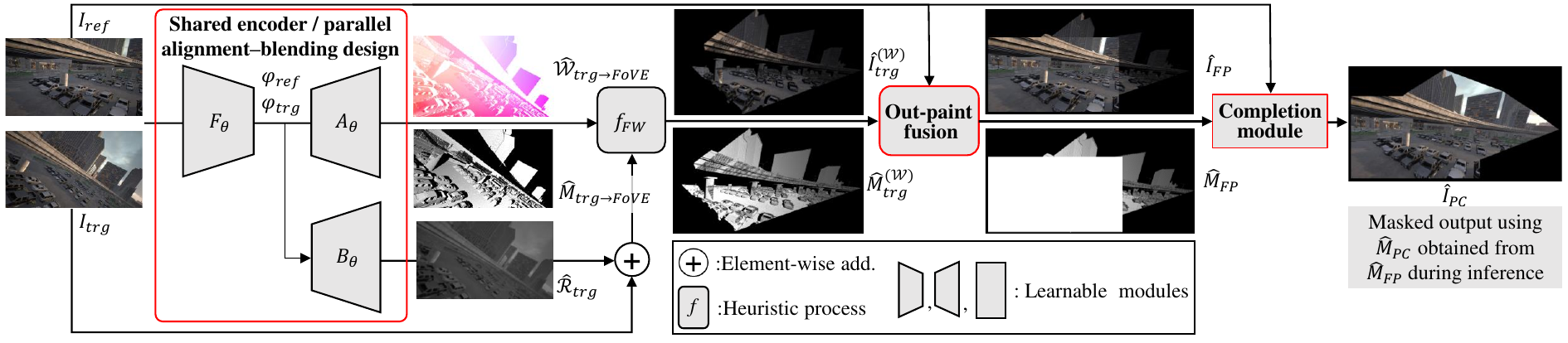}};
      \begin{scope}[x={(img.south east)}, y={(img.north west)}]
        \node[font=\footnotesize\bfseries] at (0.18, 1.03) {(a)};
        \node[font=\footnotesize\bfseries] at (0.405, 0.83) {(b)};
        \node[font=\footnotesize\bfseries] at (0.61, 0.79) {(c)};
        \node[font=\footnotesize\bfseries] at (0.83, 0.79) {(d)};
      \end{scope}
    \end{tikzpicture}
    \caption{Overview of FoVE-Former.
    (a)~Shared encoder and parallel alignment--blending (Sec.~\ref{subsec:al_bl}),
    (b)~forward warp $f_{\mathrm{FW}}$ (Sec.~\ref{subsec:warp}),
    (c)~Outpaint Fusion (Sec.~\ref{subsec:out_fusion}),
    (d)~completion module (Sec.~\ref{subsec:completion}).
    $F_\theta$: shared encoder, $A_\theta$: alignment decoder, $B_\theta$: blending decoder, $f_{\mathrm{FW}}$: forward warp.
    For clarity, visualizations in the diagram are obtained using \GroundTruth and do not represent actual network predictions.
    }
    \label{fig:model}
    \vspace{-1.5em}
\end{figure*}

FoVE requires estimators to perform fidelity-preserving stitching and its completion, i.e., the FP and PC tasks (Sec.~\ref{subsec:task}). 
These tasks require further extension of the existing approach to \ImageStitching.
Additionally, the model should work in highly underconstrained settings while maintaining computational efficiency.
Our proposed model, FoVE-Former, addresses the conventional difficulty of stitching by adopting modern deep learning-based strategies~\cite{edstedt2023roma,Zamir2021Restormer,wang2023internimage}, combined with a suitable design for novel tasks (Fig.~\ref{fig:model}). 
The model decomposes the FoVE with four step-by-step predictions: (1) three warping queries from $I_{trg}$ to the output image plane (Sec.~\ref{subsec:al_bl}); (2) confidence-aware projection image (Sec.~\ref{subsec:warp}); (3) FP image $\hat{I}_{FP}$ (Sec.~\ref{subsec:out_fusion}); (4) PC image $\hat{I}_{PC}$ (Sec.~\ref{subsec:completion}).
Hereafter, we detail the key modules and curriculum strategy that facilitate stable learning (Sec.~\ref{subsec:training}).

\subsection{Parallel Alignment and Blending}
\label{subsec:al_bl}
The first step is a prediction of the warping queries for $I_{trg}$ to the destination plane $I_{FoVE}$. 
Here, we define the warping queries as $\mathcal{W}_{trg \to FoVE}$ for the pixel-wise warping field, $M_{trg \to FoVE}$ for its confidence, and $\PhotoRes$ for photometric residuals between $I_{ref}$ and $I_{trg}$. 
Following the success of explicit warping~\cite{kweon2023pixel}, where only $\mathcal{W}_{trg \to FoVE}$ is predicted, we extend it to further enhance the geometric consistency via $M_{trg \to FoVE}$, and the photometric consistency via $\PhotoRes$.
Here, $\mathcal{W}_{trg \to FoVE} \in \mathbb{R}^{2 \times h \times w}$, with $h \times w$ the target resolution, assigns each target pixel a destination coordinate on the expanded-FoV image plane, and $M_{trg \to FoVE} \in [0,1]^{h \times w}$ estimates the geometric validity of each correspondence.
The warp is applied in the \emph{forward} direction by splatting (Sec.~\ref{subsec:warp}).
We emphasize that supervision of both quantities does not rely on correspondences with $I_{ref}$.
The \GroundTruth warp field is computed analytically from the simulator depth and camera parameters for \emph{every} target pixel (Eq.~(\ref{eq:warp_trg_to_gt})), and the \GroundTruth confidence marks pixels whose reprojected depth is consistent with the rendered depth (Sec.~\ref{sec:geo_con}).
Hence, target regions without any counterpart in $I_{ref}$, including newly expanded areas, still receive geometrically exact supervision.
What differs across regions is not the availability of supervision but the input evidence, and the predicted confidence, trained toward the \GroundTruth validity mask, indicates where such extrapolation is geometrically unreliable. We argue that the network resolves this ill-posed estimation through structural priors of natural scenes captured by the large-scale pre-trained encoder. The warp of weakly evidenced pixels is then inferred from the global scene structure shared by the reference and target views.
Pixels that are occluded or fall outside the expanded FoV, i.e., geometrically invalid ones in Sec.~\ref{sec:geo_con}, are assigned zero confidence and are excluded from splatting.
Additionally, to fully exploit the recent advances in deep learning~\cite{edstedt2023roma,Zamir2021Restormer} while maintaining computational efficiency, a further extension is applied as follows (Fig.~\ref{fig:model}\,(a)):

\noindent \textbf{Shared Encoding and Alignment.}
Rather than conventional approaches, where features for alignment and blending are extracted independently~\cite{udis, udis2, vfisnet,  kweon2023pixel, Nie2022EdgePreserved, Tang2024MGHE-Net, Xie2024SRStitcher, Jia2023PixelWiseAlignment}, we propose sharing the extraction phase for both tasks.
This design is expected to reduce computational cost and enhance structural consistency across both geometrically valid regions.  
It also enables the effective use of large-scale pre-trained models, contributing to better generalizability and strong zero-shot performance.

To achieve robustness for highly underconstrained warping, we adopt the coarse-to-fine feature extractor following RoMa~\cite{edstedt2023roma}, a strong approach for dense correspondence estimation enhanced by large-scale pre-training~\cite{oquab2023dinov2}.
The resulting alignment decoder follows an explicitly \emph{global-to-local} design.
A Gaussian-process-based global matcher first estimates a coarse warp at the 1/16 scale from all-pairs feature correlations.
Convolutional refiners then update it by predicting \emph{residual} displacements at the 1/8, 1/4, 1/2, and 1/1 scales.
Owing to the task analogy (prediction of $\mathcal{W}_{trg \to FoVE}$ and $M_{trg \to FoVE}$), the encoder/decoder design for RoMa is expected to help FoVE in geometric consistency.

\noindent \textbf{Dual-Branch Blending Decoder.} We propose directly regressing photometric residuals to compensate for the photometric gap between the inputs.
This gap, $\PhotoRes$, is obtained by a dual-branch decoder built upon Restormer~\cite{Zamir2021Restormer}.
Note that the original Restormer is intended to restore a single image using self-/cross-attention layers. 
Thus, we modify this to achieve the cross-reference between extracted features $\varphi_{ref}$ and $\varphi_{trg}$ with a new layer, Multi-Deconv Head Transposed Cross-Attention (MDTCA). 
In addition, we employ a one-way transformer block to apply asymmetric interaction, i.e., guiding only the photometric correction of $I_{trg}$ with respect to $I_{ref}$.

\subsection{Confidence-Aware Forward Warping}
\label{subsec:warp}
Provided the predicted warping queries $\hat{\mathcal{W}}_{trg \to FoVE}$, $\hat{M}_{trg \to FoVE}$ and $\PhotoResHat$, the projected image $\hat{I}_{trg}^{(\mathcal{W})}$ and its corresponding confidence $\hat{M}_{trg}^{(\mathcal{W})}$ are obtained in this layer ($f_{\mathrm{FW}}$ in Fig.~\ref{fig:model}\,(b)).
We adopt Softmax Splatting~\cite{niklaus2020softmax} for this pixel-wise warping to maintain the differentiable operation.
We presume that explicitly predicting the valid/invalid region via a confidence map encourages geometrically consistent projections by prioritizing reliable regions.

\subsection{Outpaint Fusion for Photometric Correction}
\label{subsec:out_fusion}

After the warping of $I_{trg}$ with confidence, the warped image $\hat{I}_{trg}^{(\mathcal{W})}$ is fused with the reference $I_{ref}$ to expand its FoV. 
To facilitate constraint awareness by $I_{ref}$, we introduce Outpaint Fusion (Fig.~\ref{fig:model}\,(c)), a method that fixes the brightness of $I_{ref}$ while adapting the warped target image to match its photometric properties:
\begin{gather}
    \hat{I}_{FP} = \hat{I}_{trg}^{(\mathcal{W})} \odot (E - M_{ref}) + I_{ref} \odot M_{ref}, \label{eq:i_obs_func}
\end{gather}
where $E$ is a matrix of ones, and $M_{ref}$ is a binary mask that takes the value $1$ for pixels within the region corresponding to $I_{ref}$, and $0$ outside it. The confidence map is also processed in a similar manner with Eq.~(\ref{eq:i_obs_func}):
\begin{gather}
\hat{M}_{FP} = \hat{M}_{trg \to FoVE}^{(\mathcal{W})} \odot (E - M_{ref}) + M_{ref}. \label{eq:p_obs_func}
\end{gather}
This fusion strategy ensures photometric consistency in the reference image and incorporates information from the warped target image in a geometrically consistent manner.

\subsection{Signal-Fidelity-Conscious Completion}
\label{subsec:completion}

\begin{figure}[t]
\begin{center}
    \includegraphics[clip, trim=0.1cm 0cm 0.1cm 0cm, width=\linewidth]{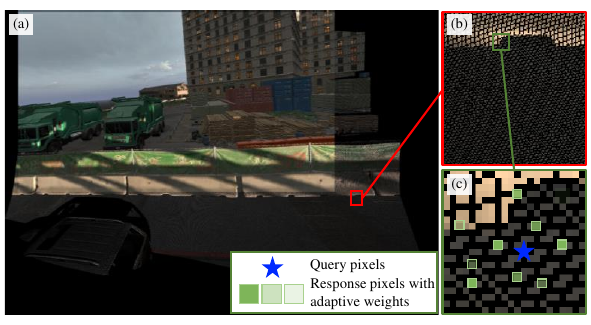}
    \vspace{-1em}
    \caption{Visualization of the sparse pixel distribution in expanded FoV regions ((a) and (b)), and the role of deformable convolution in completion (c): For (c), a higher weighting value is assigned to the visible region; otherwise, it is lower. The expanded FoV regions appear darker because of the sparse pixel distribution, as explained in Fig.~\ref{fig:convex}.}
    \label{fig:deformable-conv}
\end{center}
\vspace{-2em}
\end{figure}

The completion module (Fig.~\ref{fig:model}\,(d)) needs to handle the discretization artifacts (Fig.~\ref{fig:deformable-conv} (a) and (b)), which make the expanded image sparse and uneven. 
To address this reconstruction issue, we propose (1) a novel completion module incorporating a deformable convolutional layer~\cite{dai2017deformable} with mask-based conditioning, and (2) a test-time completion strategy.

\noindent \textbf{Patch-Wise Completion Module.}
The proposed module builds on InternImage~\cite{wang2023internimage}, and the latter module includes deformable convolutions (Fig.~\ref{fig:deformable-conv} (c)) with a modification to receive the mask $\hat{M}_{FP}$ as an additional input along with $\hat{I}_{FP}$.
The module reconstructs sparse or missing regions using mask-aware spatial priors.

Note that this completion only applies to the post-split image patch if it includes the sparse area.
Given the fixed number of patch splits, the target patches are randomly sampled for the learning phase and are all sampled for the inference phase. 

\noindent \textbf{Reference-Guided Test-Time Completion.}
While the Patch-Wise Completion Module is expected to interpolate the sparse region adequately, the post-processed image does not guarantee photometric consistency with $I_{ref}$ in its overlapping region.
To ensure photometric consistency with $I_{ref}$ in overlapping regions, we apply a two-step refinement process at the inference time.
First, we apply the convex-hull mask obtained from $\hat{M}_{FP}$ to the patch-completed and tiled image $\hat{I}_{PC}$.
Following the formulation in Eq.~(\ref{eq:i_obs_func}), we replace $\hat{I}_{trg}^{(\mathcal{W})}$ with the masked $\hat{I}_{PC}$ to complete the fusion.

\subsection{Training Strategy}
\label{subsec:training}

FoVE-Former is trained in three stages to make highly underconstrained learning feasible: optimizing alignment, blending, and completion, while keeping other components fixed.
This hierarchical approach facilitates stable convergence and prevents error propagation.
Table~\ref{table:frozen} summarizes the initialization and the trainability of each module across the stages.
Note that no module keeps pre-trained parameters frozen throughout training: the pre-trained weights serve as initialization and are fine-tuned in the stage responsible for them.

\begin{table}[t]
  \centering
  \small
  \caption{Initialization and trainability of each module across the three training stages. ``--'' indicates that the module is not yet introduced in that stage.}
  \vspace{-0.5em}
  \label{table:frozen}
  \setlength{\tabcolsep}{3pt}
  \resizebox{\linewidth}{!}{
  \begin{tabular}{l l c c c}
    \toprule
    Module & Initialization & Stage 1 & Stage 2 & Stage 3 \\
    \midrule
    Encoder (DINOv2 + CNN) & Pre-trained~\cite{oquab2023dinov2} & Trainable & Frozen & Frozen \\
    Alignment decoder & Pre-trained~\cite{edstedt2023roma} & Trainable & Frozen & Frozen \\
    Blending decoder & From scratch & -- & Trainable & Frozen \\
    Completion module & From scratch & -- & -- & Trainable \\
    \bottomrule
  \end{tabular}}
\end{table}

\noindent \textbf{Stage 1: Alignment Training.}  
The encoder and alignment decoder are optimized to estimate pixel-wise correspondences and warping fields.
The objective adapts the RoMa loss~\cite{edstedt2023roma} to FoVE, using the \GroundTruth warp field $\mathcal{W}_{trg \to FoVE}$ and confidence map $M_{trg \to FoVE}$.
For each decoder scale $s \in \{16, 8, 4, 2, 1\}$, let $\hat{\mathcal{W}}_{s}$ and $\hat{M}_{s}$ denote the predicted warp and confidence:
\begin{gather}
\mathcal{L}_{align} = \sum_{s} \lambda_s \left( \mathcal{L}^{(s)}_{warp} + w_{c}\, \mathcal{L}^{(s)}_{conf} \right),
\label{eq:loss_align}
\end{gather}
where $\mathcal{L}^{(s)}_{warp}$ applies a generalized Charbonnier penalty $\rho_s(x) = (cs)^{\alpha} ( (x/(cs))^{2} + 1 )^{\alpha/2}$ to the end-point error $x = \| \hat{\mathcal{W}}_{s} - \mathcal{W}_{trg \to FoVE} \|_2$ over pixels with valid \GroundTruth correspondence.
The confidence term $\mathcal{L}^{(s)}_{conf}$ is the binary cross-entropy between $\hat{M}_{s}$ and $M_{trg \to FoVE}$.
Both terms are computed separately for pixels whose \GroundTruth destination lies inside the reference footprint and for those whose destination falls outside it.
The two contributions are summed, so that newly expanded regions receive supervision with equal weight.
We set $\alpha = 0.5$, $c = 10^{-4}$, $w_{c} = 0.01$, and $\lambda_s = 1$ except $\lambda_1 = 2$.
Unlike the original RoMa objective, the coarse scale is supervised with the same regression form instead of regression-by-classification.

\noindent \textbf{Stage 2: Blending Training.}  
The blending decoder is trained to adjust luminance while maintaining photometric consistency with the reference image. The loss function $\mathcal{L}$ consists of the $L1$ and SSIM losses as follows:
\begin{gather}
    \mathcal{L} = \mathcal{L}_{L1}(M'_{FP} \odot \hat{I}_{FP}, M'_{FP} \odot I_{FP}) \nonumber  \\
    + 0.1 \times \mathcal{L}_{L1}((E - M_{FP}) \odot \hat{I}_{FP}, Z) \nonumber \\
    + 0.5 \times \mathcal{L}_{SSIM}(M'_{FP} \odot \hat{I}_{FP}, M'_{FP} \odot I_{FP}),
\label{eq:loss_Vc}
\end{gather}
Here, $Z$ is a matrix with all the elements set to zero, $E$ is a matrix with all the elements set to one, and $M'_{FP}=M_{FP}-M_{ref}$. The second term prevents unintended colorization in unobserved regions.
The SSIM term is computed on 1/4-scale downsampled images.
Note that completing the training up to this stage enables the model to solve the FP task.
In this task, only pixels visible in at least one input image are reconstructed, ensuring physically faithful but potentially sparse outputs.

\noindent \textbf{Stage 3: Completion Training.}  
The completion module is optimized to reconstruct missing details while preserving structural consistency. 
The same loss function as in the blending stage (Eq.~\ref{eq:loss_Vc}) is chosen, but with $\hat{I}_{PC}$, $I_{PC}$, $M'_{PC}$, and $M_{PC}$ replacing $\hat{I}_{FP}$, $I_{FP}$, $M'_{FP}$, and $M_{FP}$, respectively,
where $M'_{PC} = M_{PC} - M_{ref}$.
This configuration enables the module to solve the PC task by reconstructing sparse regions bounded by valid pixels to ensure spatial continuity.

\begin{table*}[t]
  \centering

  \captionof{table}{Comparison of failure counts. The best value is shown in bold.}
  \label{table:exp_error}
  \vspace{-0.8em}
  \setlength{\tabcolsep}{6pt}
  \begin{tabular}{lcccccc}
    \toprule 
    Model 
      & \makecell[l]{APAP\cite{zaragoza13,zaragoza14}\\\footnotesize CVPR'13 / TPAMI'14}
      & \makecell[l]{VFISNet\cite{vfisnet}\\\footnotesize JVCIR'20}
      & \makecell[l]{UDIS\cite{udis}\\\footnotesize TIP'21}
      & \makecell[l]{UDIS2\cite{udis2}\\\footnotesize ICCV'23}
      & \makecell[l]{DSFN\cite{dsfn}\\\footnotesize NeurIPS'25}
      & FoVE-Former \\
    \midrule
    Error$\downarrow$ & 204 & \textbf{0} & \textbf{0} & 19 & \textbf{0} & \textbf{0} \\
    \bottomrule
  \end{tabular}

  \vspace{0.5em}

  \captionof{table}{Quantitative evaluation results for the FP task. The best value is shown in bold.}
  \label{table:exp_obs}
  \small
  \setlength{\tabcolsep}{4pt}
  \begin{tabular}{l l c c c c}
    \toprule 
    Model & venue
      & GeoMask-PSNR$\uparrow$
      & cPSNR@0.2$\uparrow$
      & cSSIM@0.2$\uparrow$
      & cLPIPS@0.2$\downarrow$ \\ 
    \midrule
    APAP\cite{zaragoza13,zaragoza14} & CVPR'13 / TPAMI'14 & 18.98 & 18.45 & 0.6551 & 0.3078 \\
    VFISNet\cite{vfisnet}            & JVCIR'20           & 20.24 & 19.23 & 0.6539 & 0.4667 \\
    UDIS\cite{udis}                  & TIP'21             & 16.42 & 18.56 & 0.6821 & 0.3695 \\
    UDIS2\cite{udis2}                & ICCV'23            & 19.25 & 19.85 & 0.7115 & 0.3181 \\
    DSFN\cite{dsfn}                  & NeurIPS'25         & 21.02 & 20.75 & 0.7288 & 0.3313 \\
    FoVE-Former (FP)                 & --                 & 29.21 & \textbf{26.32} & \textbf{0.9090} & \textbf{0.0956} \\
    FoVE-Former (PC)                 & --                 & \textbf{31.92} & 25.22 & 0.9022 & 0.1118 \\
    \bottomrule
  \end{tabular}

  \vspace{0.5em}

  \captionof{table}{Quantitative evaluation results for the PC task.}
  \label{table:exp_gen}
  \small
  \setlength{\tabcolsep}{4pt}
  \begin{tabular}{l l c c c c}
    \toprule 
    Model & venue
      & GeoMask-PSNR$\uparrow$
      & cPSNR@0.2$\uparrow$
      & cSSIM@0.2$\uparrow$
      & cLPIPS@0.2$\downarrow$ \\ 
    \midrule
    APAP\cite{zaragoza13,zaragoza14} & CVPR'13 / TPAMI'14 & 18.14 & 18.26 & 0.6624 & 0.3047 \\
    VFISNet\cite{vfisnet}            & JVCIR'20           & 19.12 & 18.53 & 0.6583 & 0.4718 \\
    UDIS\cite{udis}                  & TIP'21             & 15.55 & 17.39 & 0.6648 & 0.3831 \\
    UDIS2\cite{udis2}                & ICCV'23            & 18.32 & 19.50 & 0.7183 & 0.3166 \\
    DSFN\cite{dsfn}                  & NeurIPS'25         & 19.93 & 20.80 & 0.7436 & 0.3248 \\
    FoVE-Former (FP)                 & --                 & 25.34 & 25.97 & 0.9145 & 0.1031 \\
    FoVE-Former (PC)                 & --                 & \textbf{28.11} & \textbf{27.63} & \textbf{0.9361} & \textbf{0.0915} \\
    \bottomrule
  \end{tabular}

\end{table*}

\begin{figure}[t]
\begin{center}
\subfloat[Raw mask.]{%
  \includegraphics[width=0.49\textwidth]{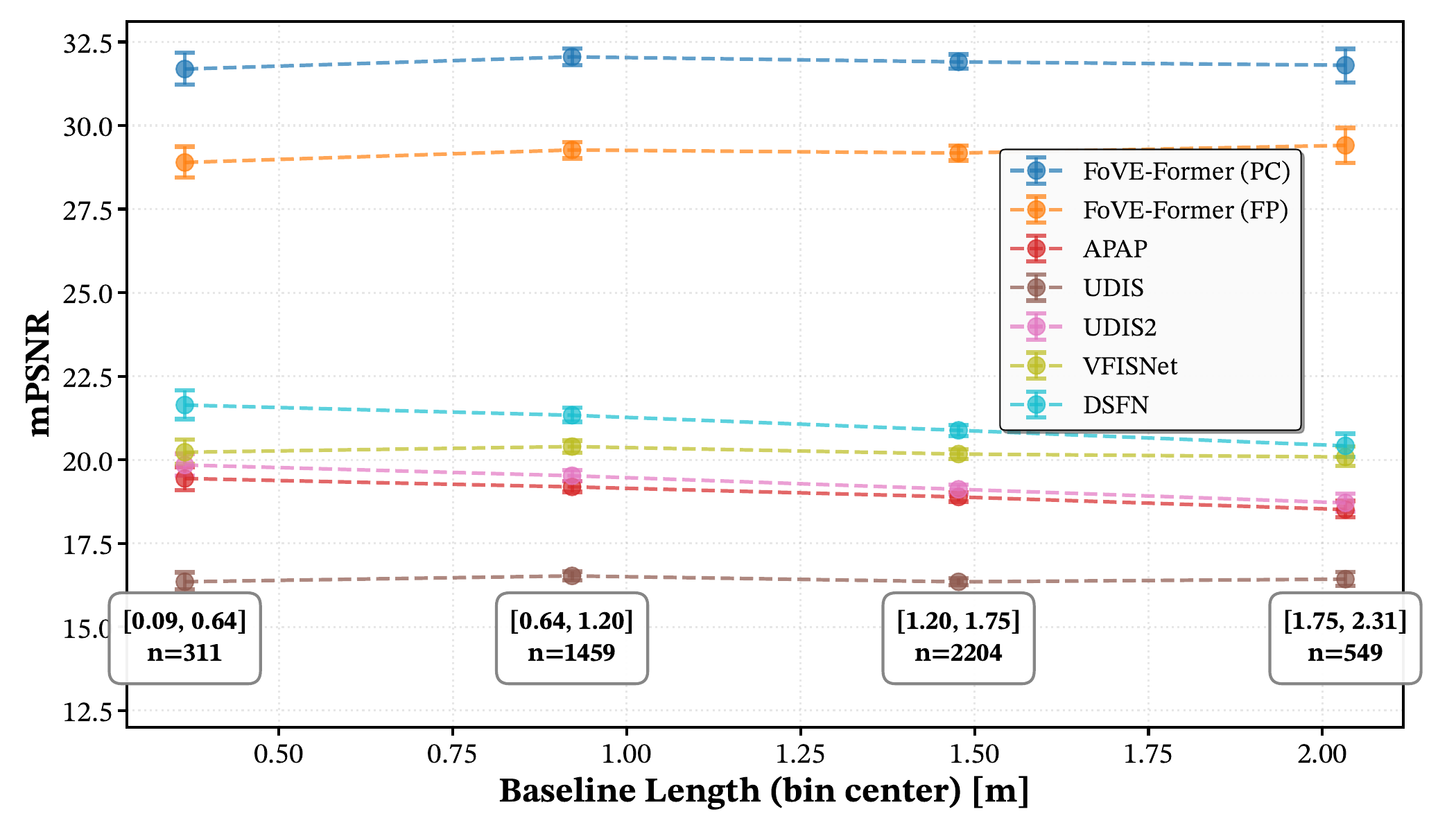}%
  \label{fig:mpsnr_trend_raw}
}
\\
\vspace{.6em}
\subfloat[Convex mask.]{%
  \includegraphics[width=0.49\textwidth]{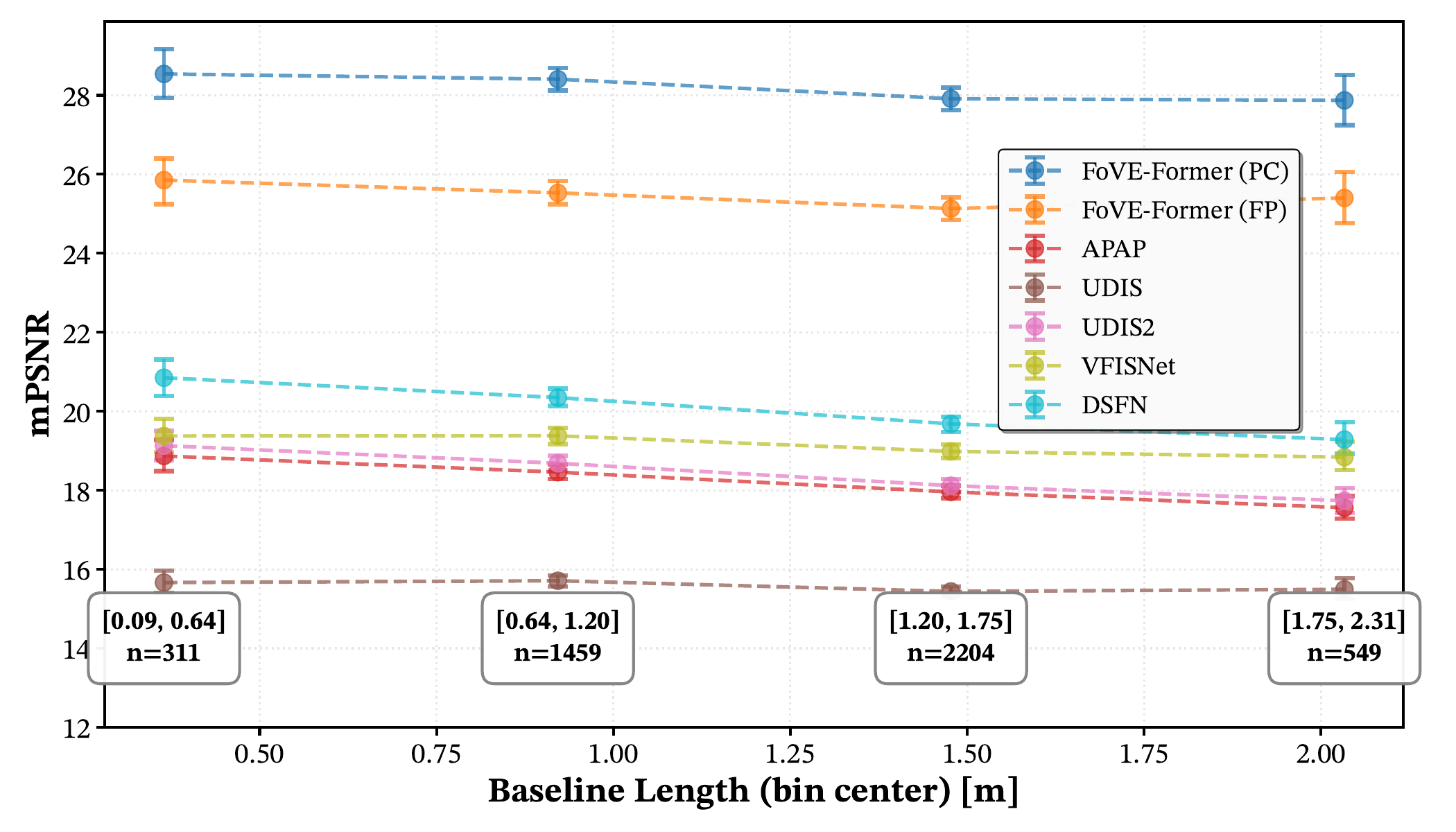}%
  \label{fig:mpsnr_trend_convex}
}
\caption{Robustness to increasing baseline lengths on SimFoVEDS, reported as mPSNR trends per baseline-length bin under two evaluation masks.
Each box indicates the baseline-length range [m] of the bin and the number of test pairs $n$ it contains.
While representative baselines degrade as the baseline grows, FoVE-Former maintains a clear margin across bins.
Under the raw-mask evaluation (a), mPSNR is preserved, which partly reflects the growing share of the pasted reference region. Under the convex-mask evaluation (b), mPSNR decreases mildly while consistently retaining the best overall performance.}
\label{fig:mpsnr_trend}
\end{center}
\vspace{-1em}
\end{figure}

\section{Experimental Validation}
\label{sec:experiments}

\subsection{Model Training and Evaluation Setup}
To validate the proposed SimFoVEDS and FoVE-Former on the FoVE formulation, we conduct extensive experiments using them. The dataset is first preprocessed to eliminate \emph{edge cases} (Sec.~\ref{sec:geo_con}), yielding 44{,}683 valid pairs, which are split into 35{,}642, 4{,}518, and 4{,}523 pairs for training, validation, and testing, respectively. 
The comparison models are then selected from existing models for \ImageStitching\footnote{The model and dataset of Kweon et al.~\cite{kweon2023pixel}, the most relevant to our study, are not evaluated owing to their unavailability as of August 2026. 
}.
FoVE-Former is trained in three stages consisting of $27$, $7$, and $32$ epochs on the \emph{train} split. We adopt a batch size of $b=8$ and use the AdamW~\cite{loshchilov2018decoupled} optimizer with a weight decay of $0.01$. The learning rates are set as follows: $5\times10^{-6}$ for the encoder, $1\times10^{-4}$ for the alignment decoder, $2.4\times10^{-3}$ for the blending decoder, and $1\times10^{-4}$ for the completion module. 
MultiStepLR~\cite{torchmultisteplr} is employed for the learning rate schedule, multiplying the learning rate by $0.1$ every $28{,}125$ iterations. For all the baseline methods, the training configurations follow those reported in their original papers. 
To maintain training on the provided GPUs (eight NVIDIA A6000), we let the encoder of FoVE-Former receive a $672\times672$ input, while the warping and completion stages receive the original resolution.
In the module (Sec.~\ref{subsec:completion}), internal patch division is performed at a resolution of $256 \times 256$.

For quantitative analysis, we adopt the proposed metric in Sec.~\ref{subsec:metric} and the failure count on the \emph{test} split. 
Here, failure is defined as either memory overflow or estimation failure, such as when a valid warp cannot be obtained.

\subsection{Quantitative Evaluation on SimFoVEDS}
Table~\ref{table:exp_error} and Table~\ref{table:exp_obs} summarize the quantitative evaluation results for the FP task. FoVE-Former achieves the lowest failure count, demonstrating its robustness in alignment. Moreover, our method outperforms all the baselines across all the evaluation metrics, confirming its superiority in geometrically accurate FoV expansion. 
Compared with those of the PC, the higher cPSNR and cSSIM scores for the FP outputs indicate that the FP task design adequately penalizes predictions in the interpolated area, which violate geometric consistency. 

Table~\ref{table:exp_gen} presents the results for the PC task evaluation. Our method consistently achieves the best performance across all the metrics. The PC prediction outperforms the FP prediction in all metrics, demonstrating the contribution of the completion module in reconstructing missing regions.

\begin{table}[t]
  \centering
  \small
  \caption{Region-wise PSNR on SimFoVEDS (FP evaluation, raw mask). The overlapping ($M_{trg} \cap M_{ref}$) and newly expanded ($M_{FP} - M_{ref}$) regions are evaluated separately on the final outputs of all methods, with identical valid-pixel masking. $^{*}$By design of our fidelity-oriented formulation, the outputs of FoVE-Former contain $I_{ref}$ pasted into the overlapping region. These entries thus measure reference-preservation fidelity rather than alignment quality, which is compared on the expanded regions and in Table~\ref{table:ablation_warp}. The best value on the expanded regions is shown in bold.}
  \label{table:exp_region}
  \setlength{\tabcolsep}{4pt}
  \begin{tabular}{l c c}
    \toprule
    Method & Overlap PSNR$\uparrow$ & Expanded PSNR$\uparrow$ \\
    \midrule
    APAP\cite{zaragoza13,zaragoza14} & 20.57 & 19.63 \\
    VFISNet\cite{vfisnet} & 23.46 & 15.07 \\
    UDIS\cite{udis} & 19.15 & 18.11 \\
    UDIS2\cite{udis2} & 21.05 & 19.26 \\
    DSFN\cite{dsfn} & 22.21 & 19.35 \\
    FoVE-Former (FP) & 41.99$^{*}$ & 24.55 \\
    FoVE-Former (PC) & 41.98$^{*}$ & \textbf{25.02} \\
    \bottomrule
  \end{tabular}
\end{table}

Following the region decomposition of FoVE, we further report region-wise accuracy in Table~\ref{table:exp_region}, separating the overlapping region from the newly expanded region.
On the newly expanded regions, which are the core of the FoV expansion task, FoVE-Former attains 24.55 (FP) and 25.02 (PC) in the expanded-region PSNR, whereas the strongest baseline remains at 19.63.
The overlapping-region entries of our method reflect the fidelity of reference preservation and saturate around 42, as the reference image is pasted there by design.
For this reason, we additionally report GeoMask-PSNR restricted to the newly expanded region $M_{y} - M_{ref}$: 17.88 for the FP and 21.11 for the PC on the raw mask. Note that these strict values also include pixels unreached by warping.

Finally, we further validate the robustness of our proposal under increasing baseline lengths (i.e., stronger parallax and more underconstrained correspondence estimation) by reporting mPSNR trends under two evaluation masks, where mPSNR denotes GeoMask-PSNR computed with the respective mask.
Under the raw-mask ($M_{FP}$) evaluation (Fig.~\ref{fig:mpsnr_trend}~(a)), mPSNR is maintained for larger baselines.
Note that this apparent stability partly reflects the growing share of the pasted reference region at larger baselines (Table~\ref{table:exp_region}), so we base the robustness reading on the convex-mask evaluation.
Under the convex-mask ($M_{PC}$) evaluation (Fig.~\ref{fig:mpsnr_trend}~(b)), mPSNR slightly decreases. 
However, the degradation remains mild compared to the competing methods, and our approach consistently retains the best overall performance.
We attribute this robustness in wide-baseline settings to the coarse-to-fine correspondence estimation, with global feature-aware blending and local completion further mitigating residual misalignment and missing regions.

\begin{figure}[t!]
\begin{center}
    \includegraphics[clip, trim=0cm 0cm 0cm 0cm, width=\linewidth]{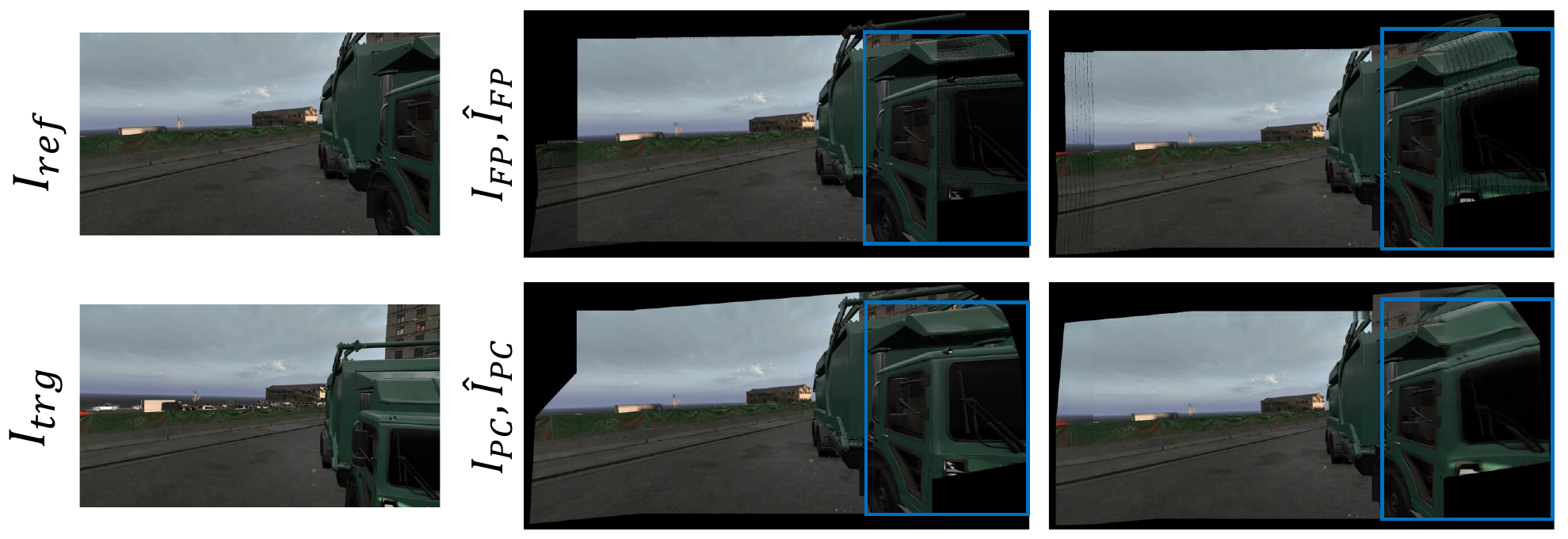}\\\vspace{-0.5em}
    \makebox[\linewidth][c]{%
      \begin{footnotesize}
        \parbox{0.28\linewidth}{\centering Inputs}%
        \parbox{0.38\linewidth}{\centering \GroundTruth}%
        \parbox{0.34\linewidth}{\centering \textbf{FoVE-Former}}%
      \end{footnotesize}
    }\\
    \caption{Comparison of two task outputs from FoVE-Former.
    The two input images (left column) form an input pair that is shared across both tasks.  
    The first row of the \GroundTruth and FoVE-Former columns shows the results of the FP task, and the second row corresponds to the PC task.  
    The colored boxes indicate the regions of interest used for qualitative evaluation in the subsequent figures.
    }
    \label{fig:vc-cv}
\end{center}
\vspace{-1.5em}
\end{figure}

\begin{figure*}[t!]
\begin{center}
    \includegraphics[clip, trim=0cm 0cm 0cm 0cm, width=\textwidth]{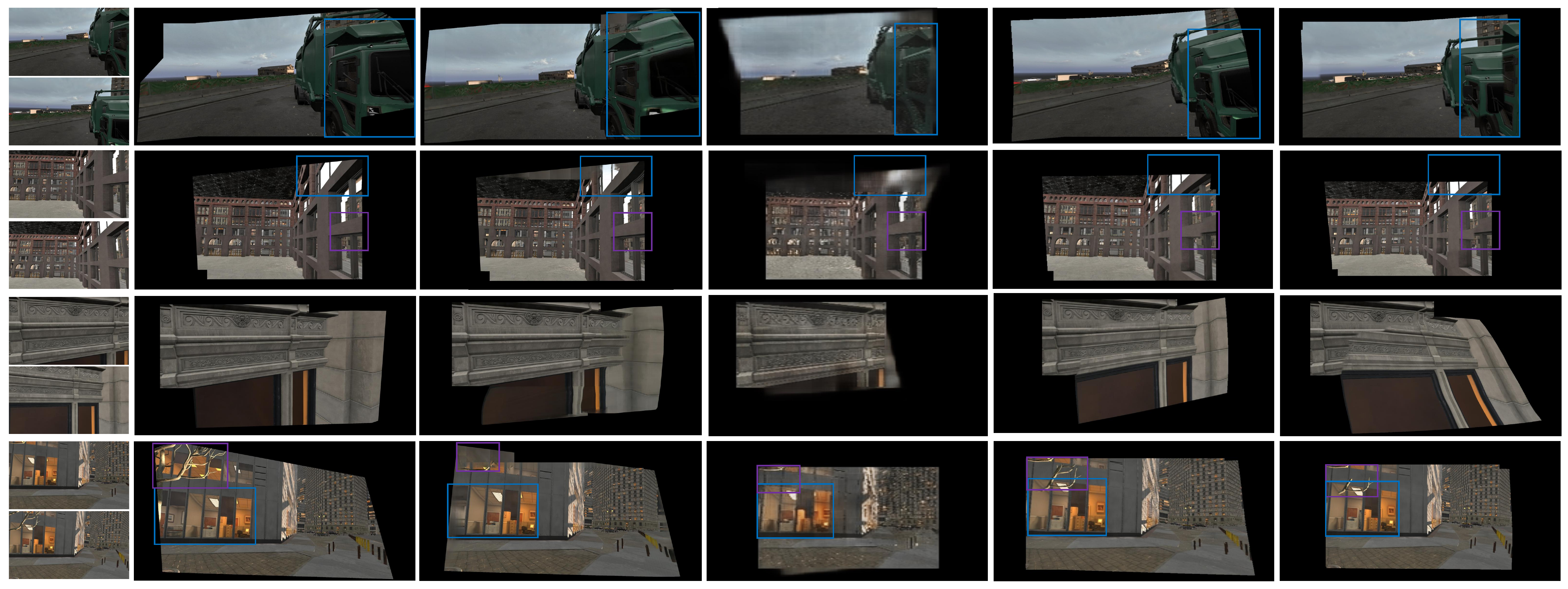}\\\vspace{-0.5em}
    \makebox[\textwidth][c]{%
      \begin{footnotesize}
        \parbox{0.07\textwidth}{\centering Inputs}%
        \parbox{0.19\textwidth}{\centering \GroundTruth}%
        \parbox{0.19\textwidth}{\centering \textbf{FoVE-Former (PC)}}%
        \parbox{0.18\textwidth}{\centering VFISNet\cite{vfisnet}}%
        \parbox{0.18\textwidth}{\centering DSFN\cite{dsfn}}%
        \parbox{0.18\textwidth}{\centering UDIS2\cite{udis2}}%
      \end{footnotesize}
    }
    \vspace{-1.5em}
    \caption{Comparison between FoVE-Former and existing methods for PC tasks across four scenes. For each input, the upper and lower rows represent $I_{ref}$ and $I_{trg}$, respectively.
    ``N/A'' denotes failure cases due to estimation errors or memory issues.}
    \label{fig:output}
\end{center}
\vspace{-1.5em}
\end{figure*}

\subsection{Qualitative Evaluation on SimFoVEDS}

\noindent \textbf{FP and PC Output.}
Fig.~\ref{fig:vc-cv} compares the two task outputs.
In the first row, the FP task results exhibit geometrically and photometrically proper reconstructions in the expected visible regions, leading to sparse predictions with characteristic stripe-like patterns.
By contrast, the second row shows the result of the PC task, which completes these sparse areas while maintaining consistency, producing visually smooth and natural outputs. These qualitative results confirm that FoVE-Former provides appropriate estimations for both tasks defined in the FoVE benchmark.

\begin{figure}[t!]
\begin{center}
    \includegraphics[clip, trim=0cm 0cm 0cm 0cm, width=\linewidth]{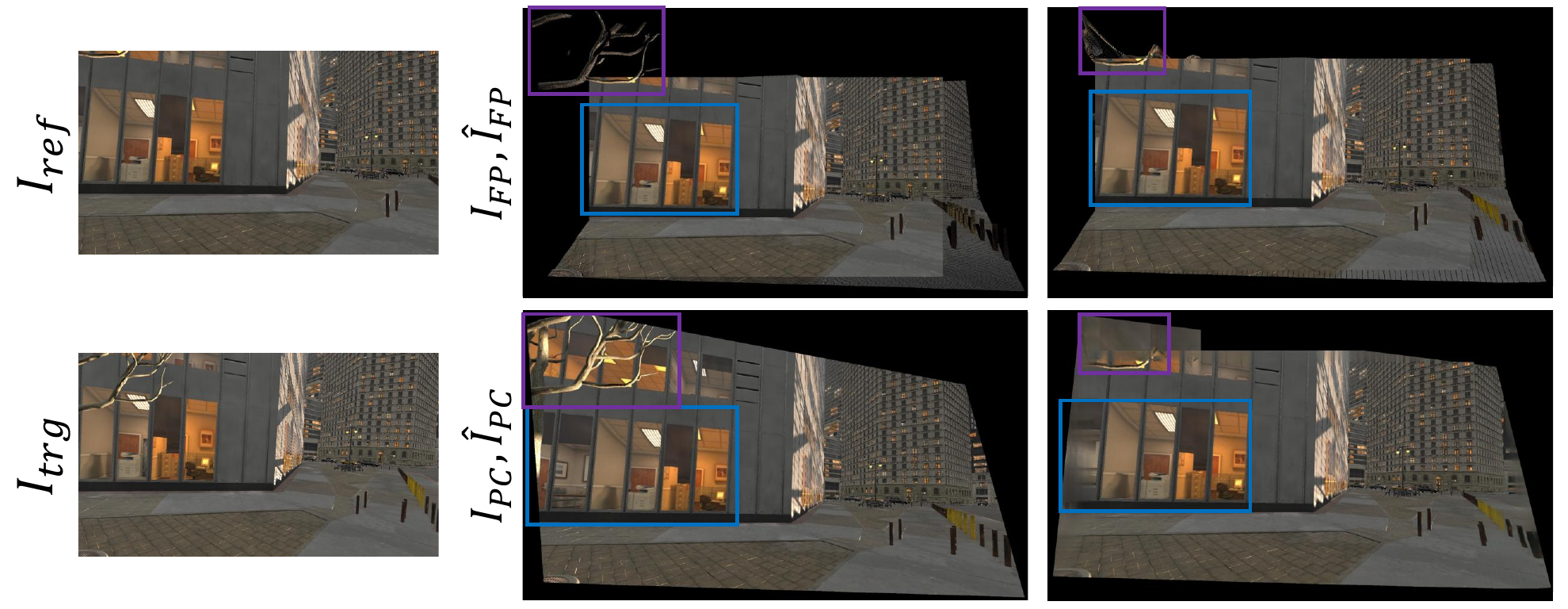}\\\vspace{-0.5em}
    \makebox[\linewidth][c]{%
      \begin{footnotesize}
        \parbox{0.30\linewidth}{\centering Inputs}%
        \parbox{0.37\linewidth}{\centering \GroundTruth}%
        \parbox{0.30\linewidth}{\centering \textbf{FoVE-Former}}%
      \end{footnotesize}
    }
    \vspace{-1.5em}
    \caption{
    Detailed analysis of the fourth-row scene in Fig.~\ref{fig:output}. This figure's arrangement follows that of Fig.~\ref{fig:vc-cv}.
    As seen in $I_{FP}$, the upper-left region contains sparse or missing pixels because of limited visibility from inputs.
    }
    \label{fig:vc-cv_limit}
\end{center}
\vspace{-2em}
\end{figure}

\noindent \textbf{Comparison with Baselines.}
Fig.~\ref{fig:output} highlights the superiority of our method over prior approaches.
In the large parallax (larger than $629 [\text{px}]$) scenes,  the structure and exposure are faithfully reconstructed without distortion (the first rows).
In the relatively easy scenes, our method still results in better preservation of edges and fewer artifacts than the baseline methods (the second and third rows).
The last example presents a challenging setting where thin foreground branches extend over the reference image (the fourth row).
Whereas other methods (1) introduce ghosting or (2) fail FoV expansion, our method (1) suppresses ghosting and (2) attempts to reconstruct the surrounding regions in a spatially plausible manner, particularly around the upper-left branches.
However, as shown in $I_{FP}$ of Fig.~\ref{fig:vc-cv_limit}, the upper-left region suffers from severe pixel sparsity because of occlusion and depth discontinuity between the branches and the wall.
This lack of valid input, combined with the absence of geometric cues, leads to blur in the completed output.

\begin{figure*}[t!]
\begin{center}
    \includegraphics[clip, trim=0cm 0cm 0cm 0cm, width=\textwidth]{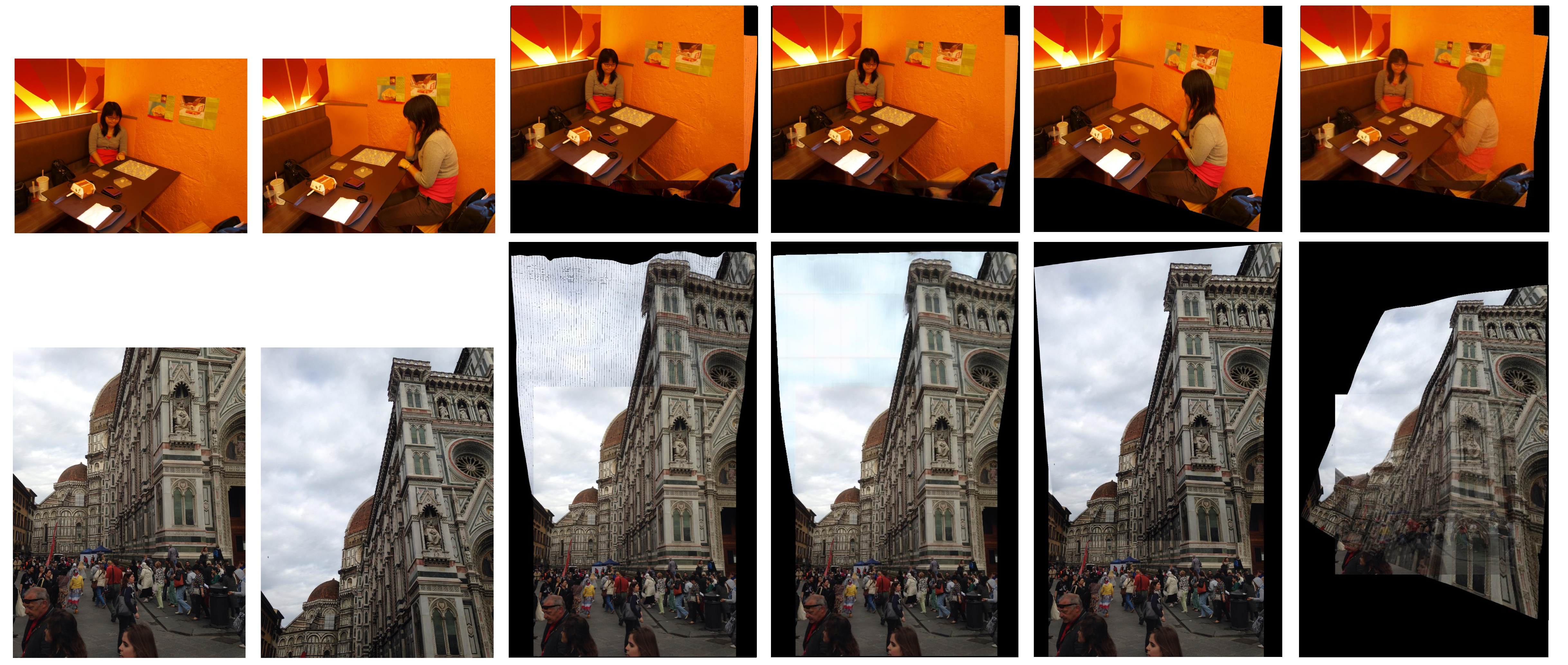}
    \\
    \vspace{-0.4em}
    \makebox[\textwidth][c]{%
      \begin{footnotesize}
        \parbox{0.16\textwidth}{\centering $I_{ref}$}%
        \parbox{0.15\textwidth}{\centering $I_{trg}$}%
        \parbox{0.18\textwidth}{\centering \textbf{FoVE-Former (FP)}}%
        \parbox{0.16\textwidth}{\centering \textbf{FoVE-Former (PC)}}%
        \parbox{0.17\textwidth}{\centering DSFN\cite{dsfn}}%
        \parbox{0.18\textwidth}{\centering UDIS2\cite{udis2}}%
      \end{footnotesize}
    }\\
    \vspace{-0.5em}
    \caption{Qualitative comparisons on the RWCC collection~\cite{tris}. The scenes are originally from Lin et al.~\cite{sva} (top row) and Chen and Chuang~\cite{niswgsp} (bottom row).}
    \label{fig:tris_qualitative}
\end{center}
\vspace{-1.5em}
\end{figure*}

\begin{figure*}[t!]
\begin{center}
    \includegraphics[clip, trim=0cm 0cm 0cm 0cm, width=\textwidth]{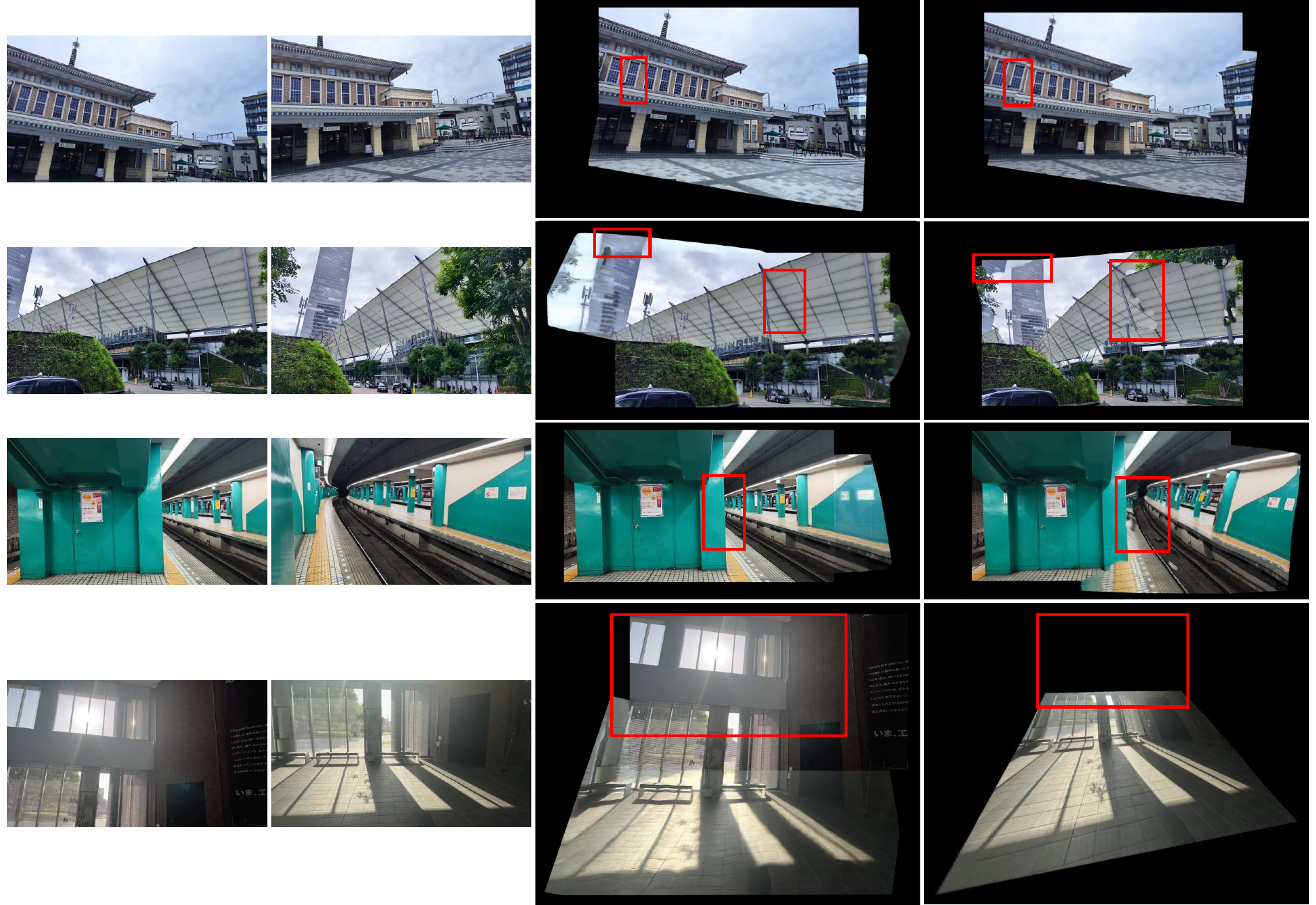}
    \\
    \vspace{-0.em}
    \makebox[\textwidth][c]{%
      \begin{footnotesize}
        \parbox{0.18\textwidth}{\centering $I_{ref}$}%
        \parbox{0.21\textwidth}{\centering $I_{trg}$}%
        \parbox{0.33\textwidth}{\centering \textbf{FoVE-Former (PC)}}%
        \parbox{0.28\textwidth}{\centering UDIS2\cite{udis2}}%
      \end{footnotesize}
    }\\
    \vspace{-0.5em}
    \caption{
    Zero-shot generalization for (1) outdoor wide-view scenes (the first and second rows) and (2) indoor scenes with complex occlusions (the third and fourth rows). 
    The red-boxed areas highlight that FoVE-Former provides more geometrically consistent reconstructions than UDIS2~\cite{udis2} does.
}
    \label{fig:wild_image}
\end{center}
\vspace{-1em}
\end{figure*}

\begin{figure*}[t!]
\begin{center}
    \includegraphics[width=\linewidth]{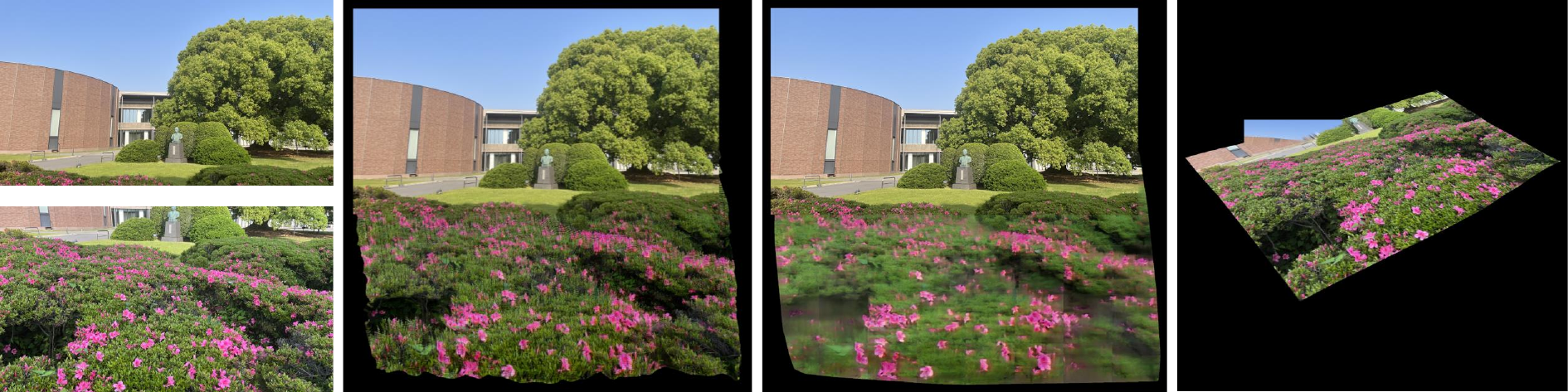}
    \makebox[\linewidth][c]{
      \begin{footnotesize}
        \parbox{0.22\linewidth}{\centering Inputs}
        \parbox{0.26\linewidth}{\centering \textbf{FoVE-Former (FP)}}
        \parbox{0.26\linewidth}{\centering \textbf{FoVE-Former (PC)}}
        \parbox{0.25\linewidth}{\centering UDIS2\cite{udis2}}
      \end{footnotesize}
    }
    \vspace{-1.5em}
    \caption{
    Zero-shot minimal-overlap scenario (3). FoVE-Former aligns accurately whereas UDIS2~\cite{udis2} fails. Unlike the FP output, the PC output blurs high-frequency details in non-overlapping areas.
    The results indicate that geometric awareness is achieved while photometric smoothness in those areas is still challenging.  
    }
    \label{fig:wild_image_natural}
\end{center}
\vspace{-1.5em}
\end{figure*}

\begin{figure*}[t!]
\begin{center}
    \includegraphics[width=\textwidth]{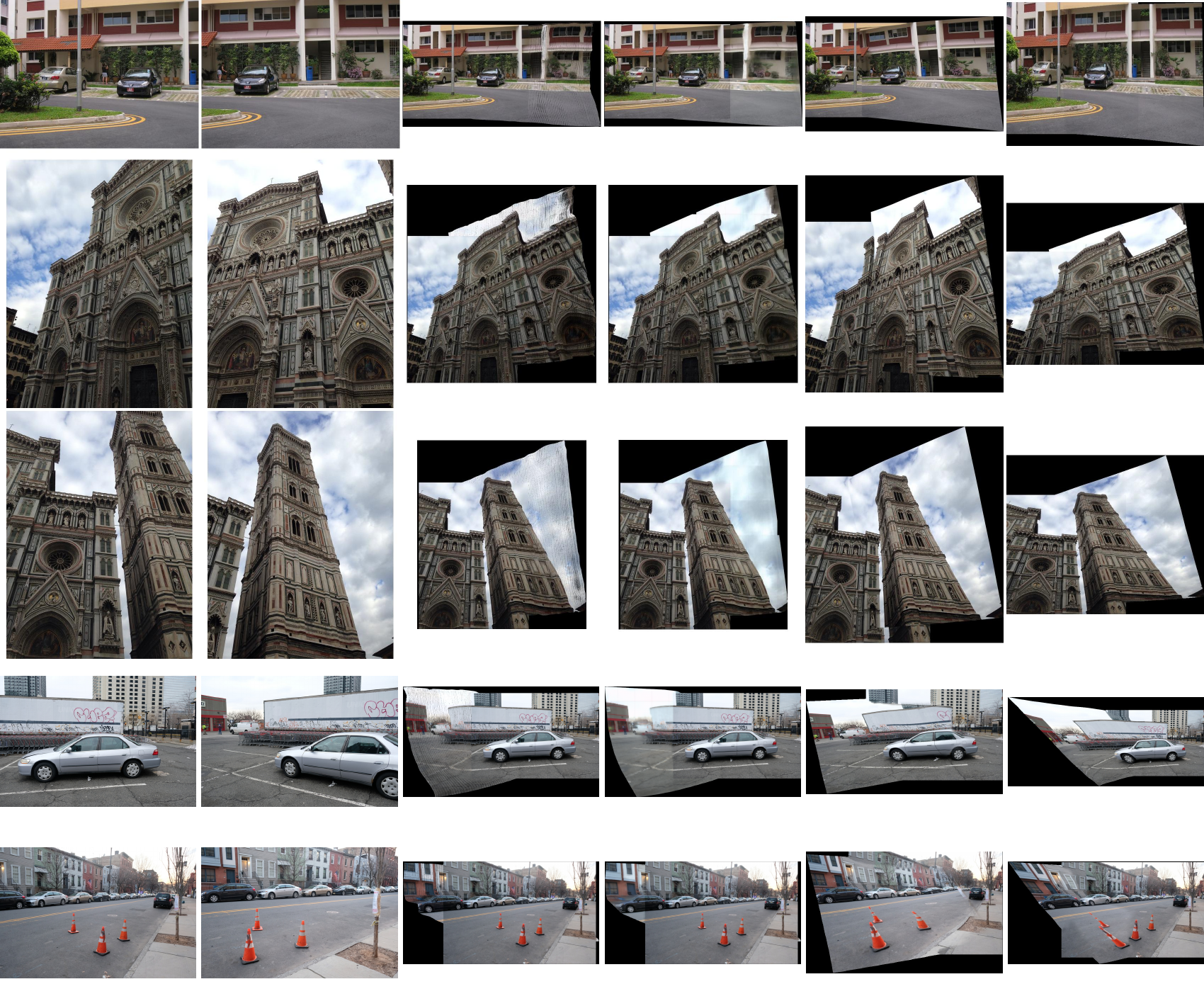}
    \\
    \vspace{-0.4em}
    \makebox[\textwidth][c]{%
      \begin{footnotesize}
        \parbox{0.17\textwidth}{\centering $I_{ref}$}%
        \parbox{0.17\textwidth}{\centering $I_{trg}$}%
        \parbox{0.175\textwidth}{\centering \textbf{FoVE-Former (FP)}}%
        \parbox{0.16\textwidth}{\centering \textbf{FoVE-Former (PC)}}%
        \parbox{0.18\textwidth}{\centering DSFN\cite{dsfn}}%
        \parbox{0.17\textwidth}{\centering UDIS2\cite{udis2}}%
      \end{footnotesize}
    }\\
    \vspace{-0.5em}
    \caption{Qualitative comparisons on five real-world image pairs. The first row shows a residential scene from Gao et al.~\cite{dual_homo_warp}, and the second and third rows show cathedral scenes from Chen and Chuang~\cite{niswgsp}. These three examples are distributed in the RWCC collection~\cite{tris}. The fourth and fifth rows show a nearby car in front of a wall and high-rise buildings and traffic cones in front of houses across the street, respectively. Both image pairs are from Multiple Registrations~\cite{herrmann2018robust}. Together, the five pairs cover scenes with structures at different depths and spatially varying inter-view displacement. Full views are shown to assess their spatial arrangement across the expanded field of view. Output aspect ratios are preserved when resizing for display.}
    \label{fig:challenging_rwcc}
\end{center}
\vspace{-1.5em}
\end{figure*}

\begin{table*}[t]
  \centering
  \small
  \caption{Ablation study on parallel processing and the shared encoder. ``Conventional’’ denotes the sequential configuration, Ours$\dagger$ denotes the parallel architecture without encoder sharing, and Ours denotes the full FoVE-Former. The runtime is the mean $\pm$ std with the median in parentheses (13 pairs are excluded for Ours$\dagger$ owing to out-of-memory failures). The best value is shown in bold.}
  \vspace{-0.5em}
  \label{table:ablation_parallel}
  \setlength{\tabcolsep}{3.5pt}
    \begin{tabular}{c|cc|cccc|cc}
    \toprule
    Method & Parallel & Shared & GeoMask-PSNR$\uparrow$ & cPSNR@0.2$\uparrow$ & cSSIM@0.2$\uparrow$ & cLPIPS@0.2$\downarrow$ & T MACs$\downarrow$ & s/pair$\downarrow$ \\
    \midrule
    Conventional &   &   & 29.61 & 23.42 & 0.8126 & 0.1514 & 3.308 & \textbf{2.709 $\pm$ 1.120} (2.472) \\
    Ours$\dagger$ & \checkmark &   & \textbf{30.07} & 26.29 & \textbf{0.9095} & 0.0963 & 3.290 & 2.778 $\pm$ 1.120 (2.535) \\
    \textbf{Ours} & \checkmark & \checkmark & 29.21 & \textbf{26.32} & 0.9090 & \textbf{0.0956} & \textbf{2.974} & 2.711 $\pm$ 1.204 (2.452) \\
    \bottomrule
    \end{tabular}
\end{table*}

\begin{table*}[t]
  \centering
  \small
  \caption{Quantitative evaluation of Outpaint Fusion compared with conventional blending methods. The best value is shown in bold.}
  \label{table:ablation_outpaint}
  \vspace{-0.2em}
  \setlength{\tabcolsep}{6pt}
  \begin{tabular}{l l c c c c}
    \toprule
    Method & venue & GeoMask-PSNR$\uparrow$ & cPSNR@0.2$\uparrow$ & cSSIM@0.2$\uparrow$ & cLPIPS@0.2$\downarrow$ \\
    \midrule
    Averaging~\cite{zaragoza13,zaragoza14} & CVPR’13 / TPAMI’14 & 20.51 & 20.98 & 0.7089 & 0.2737 \\
    USFB~\cite{udis2} & ICCV’23 & 23.29 & 23.37 & 0.7686 & 0.1416 \\
    \textbf{Outpaint Fusion (Ours)} & -- & \textbf{29.21} & \textbf{26.32} & \textbf{0.9090} & \textbf{0.0956} \\
    \bottomrule
  \end{tabular}
\end{table*}

\subsection{Qualitative Evaluation on the RWCC Collection}
\label{subsec:rwcc_eval}

Although SimFoVEDS enables fidelity-oriented evaluation, assessing applicability to real-world conditions remains essential.
We first evaluate the proposed method on the RWCC collection~\cite{tris}, a public set of real-world challenging cases assembled from six earlier parallax-focused stitching studies~\cite{dual_homo_warp,sphp,aanap,niswgsp,li2017parallax,zhang2020content}.
Fig.~\ref{fig:tris_qualitative} presents qualitative comparisons with representative previous methods. Note that the quantitative evaluation is omitted, as the dataset lacks GT signals for full-image FoV expansion and existing stitching metrics are largely \emph{overlap-centric} (see Sec.~\ref{subsec:metric}).
In the indoor scene, conventional methods often exhibit object-level inconsistencies across the FoV, where a person originally visible in $I_{ref}$ disappears, or a person from $I_{trg}$ emerges as a ghosted duplicate in the expanded region.
FoVE-Former avoids these failures and maintains a consistent reconstruction without removing the $I_{ref}$ content or duplicating content from $I_{trg}$.
We conjecture that this behavior is attributed to the proposed FoV expansion formulation, which is centered on preserving the reference content while expanding the field of view around $I_{ref}$.
In the outdoor scene, FoVE-Former suppresses boundary misalignment of structures more effectively than DSFN, resulting in cleaner transitions along building edges.
At the same time, a domain-gap limitation is observed: overly smooth pixel warping can introduce subtle geometric distortions on fine structures.
In addition, the PC output may introduce perceptual smoothing due to completion, which can attenuate high-frequency details in non-overlapping regions.

\subsection{In-the-Wild Evaluation}

While the RWCC evaluation confirms competitiveness on a conventional benchmark, its typical scenes exercise moderate parallax and overlap, and single stress factors are difficult to isolate. To probe robustness under more challenging conditions that previous benchmarks do not address, such as wider parallax, extreme tilt changes, and    minimal overlap, we conduct zero-shot in-the-wild evaluation using diverse real-world image pairs:
(1) outdoor scenes, where wide coverage hinders consistent global alignment; 
(2) indoor scenes, with significant depth discontinuities and occlusions; 
and (3) minimal-overlap conditions under large tilt changes.
All scenes are captured at a resolution of $1920 \times 1080$, using an iPhone 13 mini.
For qualitative comparison, we use UDIS2 as a strong perceptual baseline.
It attains the lowest cLPIPS@0.2 among existing learning-based methods on our benchmark (Tables~\ref{table:exp_obs}--\ref{table:exp_gen}).

In Fig.~\ref{fig:wild_image}, we present the reconstructions for scenarios (1) and (2), respectively.
Overall, our method better handles wide scenes and complex indoor geometry than UDIS2 does, 
achieving better structural consistency through plausible alignment.
The first and second rows depict the results of scenario (1). UDIS2 fails in these scenarios, exhibiting noticeable misalignments within highlighted regions. Conversely, our method achieves seamless alignment, effectively preventing visible discontinuities. 
The third and fourth rows illustrate scenario (2). In the third row, UDIS2 prioritizes visual smoothness at the expense of structural linearity, incorrectly displaying vanishing points of rail tracks. In contrast, our approach maintains correct occlusions and preserves structural integrity even outside overlapping areas. In the fourth row, UDIS2 fails to represent perpendicular wall--floor intersections properly, resulting in missing walls. Our method consistently captures depth discontinuities and accurately reconstructs geometric relationships. However, it exhibits photometric inconsistencies, indicating a limitation in handling extreme lighting variations.

Fig.~\ref{fig:wild_image_natural} presents the results under scenario (3).
Our proposed FoVE-Former successfully achieves smoother and more consistent alignment (especially at the FP output) than UDIS2 does under this challenging condition.
However, we also observe a limitation in our PC output. Specifically, in the flower meadow area, perceptually sensitive high-frequency details become blurred.
We presume that this limitation is inherent in the distortion minimization strategy adopted for FoVE-Former to produce PC output.

\subsection{Challenging Real-World Cases}
\label{subsec:challenging}

Fig.~\ref{fig:challenging_rwcc} presents five real-world image pairs to examine spatially varying inter-view displacement among scene structures at different depths. The first row is a residential scene from Gao et al.~\cite{dual_homo_warp}, and the second and third rows are cathedral scenes from Chen and Chuang~\cite{niswgsp}. The fourth and fifth rows are from Multiple Registrations~\cite{herrmann2018robust}. They show a nearby car in front of a wall and high-rise buildings and traffic cones in front of houses across the street, respectively.
The comparison tests whether the methods preserve the spatial arrangement of these structures across the expanded field of view.
The full views compare the global layout. In the car scene, FoVE-Former preserves the spatial relation between the nearby car and the wall and buildings behind it. In the cone scene, it preserves the three cones as separate upright objects with respect to the road and houses. In the car scene, the road or building layout is more distorted in the DSFN and UDIS2 outputs than in the FoVE-Former outputs. In the cone scene, DSFN bends and displaces the cones and curves the road, whereas UDIS2 bends the left cone toward the road. Across these two scenes, FoVE-Former shows less structural distortion than DSFN and UDIS2 when nearby and distant structures have different inter-view displacements. This relative advantage is consistent with its pixel-wise warp, which assigns a destination coordinate to each target pixel and can represent local changes in apparent displacement caused by depth discontinuities.
Since no \GroundTruth exists for these scenes, the comparison remains qualitative.

The real-world evaluations in Sections~\ref{subsec:rwcc_eval} and \ref{subsec:challenging} show the application of FoVE-Former without additional training on these image pairs. The model combines training on fidelity-oriented data with photometric and geometric guidance and large-scale pretrained features~\cite{oquab2023dinov2}.

\begin{table*}[t]
  \centering
  \small
  \caption{Ablation study on the warp parameterization. ``Dense'' denotes the learned dense warp of FoVE-Former, and ``Homo'' replaces it with a global homography fitted to the model's own most confident correspondences, with all the other components fixed. The expanded-region PSNR is computed on $M_{FP} - M_{ref}$ (FP) or $M_{PC} - M_{ref}$ (PC) with identical valid-pixel masking, from unrounded per-pair differences. The best value is shown in bold.}
  \vspace{-0.5em}
  \label{table:ablation_warp}
  \setlength{\tabcolsep}{5pt}
  \begin{tabular}{l l cc cc cc}
    \toprule
    & & \multicolumn{2}{c}{Expanded PSNR$\uparrow$} & \multicolumn{2}{c}{GeoMask-PSNR$\uparrow$} & \multicolumn{2}{c}{cLPIPS@0.2$\downarrow$} \\
    Task & Mask & Dense & Homo & Dense & Homo & Dense & Homo \\
    \midrule
    FP & raw    & \textbf{24.55} & 21.00 & \textbf{29.21} & 26.16 & \textbf{0.0956} & 0.1378 \\
    FP & convex & \textbf{23.73} & 20.33 & \textbf{25.34} & 23.74 & \textbf{0.1031} & 0.1476 \\
    PC & raw    & \textbf{25.02} & 21.61 & \textbf{31.92} & 27.62 & \textbf{0.1118} & 0.1492 \\
    PC & convex & \textbf{23.81} & 20.95 & \textbf{28.11} & 25.00 & \textbf{0.0915} & 0.1408 \\
    \bottomrule
  \end{tabular}
\end{table*}

\begin{table}[t]
  \centering
  \small
  \caption{Three-axis cross-tabulation of the Dense-versus-Homo expanded-region PSNR gap (FP, raw mask). Each axis is split at the median. $\Delta$ = Dense $-$ Homo. The bold row marks the most challenging condition.}
  \vspace{-0.5em}
  \label{table:ablation_warp_cross}
  \setlength{\tabcolsep}{3pt}
  \begin{tabular}{cccrcr}
    \toprule
    Overlap & Texture & Parallax & $N$ & $\Delta$ & Win\,\% \\
    \midrule
    High & High & High & 279 & $+3.48$ & 94.3 \\
    High & High & Low  & 862 & $+4.02$ & 95.4 \\
    High & Low  & High & 205 & $+3.24$ & 90.7 \\
    High & Low  & Low  & 815 & $+3.86$ & 92.8 \\
    Low  & High & High & 746 & $+3.20$ & 90.5 \\
    Low  & High & Low  & 274 & $+3.37$ & 91.6 \\
    \textbf{Low}  & \textbf{Low}  & \textbf{High} & \textbf{931} & $\mathbf{+3.15}$ & \textbf{87.8} \\
    Low  & Low  & Low  & 210 & $+3.88$ & 94.8 \\
    \bottomrule
  \end{tabular}
\end{table}

\subsection{Ablation Study}

To assess the effectiveness of the proposed components of FoVE-Former, we conducted a series of ablation experiments on the proposed encoder-decoder, Outpaint Fusion, and warp parameterization modules.

\vspace{1mm}
\noindent \textbf{Encoder Sharing and Parallel Blending.}
\label{subsec:ablation_shared_encoder}
To clarify the impact of the encoder-sharing strategy,
we compare three configurations: (1) the sequential approach (Conventional)\footnote{We implement this by moving the blending decoder to be fed $\hat{I}_{FP}$ to complete the reconstruction photometrically, rather than dealing with $I_{ref}$ and $I_{trg}$.}, (2) a parallel architecture without encoder sharing (Ours $\dagger$), and (3) parallel processing with a shared encoder (Ours, full FoVE-Former). Each configuration is trained independently to ensure a fair comparison.
To quantify computational efficiency, we measure the number of multiply accumulate operations (MACs) and the inference time per pair.
The inference time is measured on a single NVIDIA RTX A6000 with a batch size of 1 and $1920 \times 1080$ inputs from the SimFoVEDS test split (the same protocol as Table~\ref{table:runtime}).

Table~\ref{table:ablation_parallel} summarizes the results.
The full proposed model (Ours) attains the lowest MACs with only a slight performance drop compared with the intermediate variant (Ours$\dagger$).
The three variants have comparable mean runtimes (2.709, 2.778, and 2.711~s/pair for the sequential, independent-parallel, and shared-encoder configurations, respectively); Ours$\dagger$ excludes 13 out-of-memory pairs.
Compared with the sequential baseline, the proposed method substantially improves the cPSNR, cSSIM, and cLPIPS scores.
We conjecture that the shared encoder exploits alignment-induced warp features to enhance structural consistency across these extended areas.
However, a slight degradation in GeoMask-PSNR is observed, likely because encoder sharing favors global consistency over precise reconstruction within valid regions.

\vspace{1mm}
\noindent \textbf{Outpaint Fusion.}
\label{subsec:ablation_outpaint_fusion}
To evaluate the effectiveness of Outpaint Fusion, we compared it against two competitive blending methods: a conventional one from APAP~\cite{zaragoza13,zaragoza14} and an Unsupervised Seam-Focused Blending (USFB) from UDIS2~\cite{udis2}.
To clarify its contribution, we share the same inputs (i.e., the warped image $\hat{I}_{trg}^{(\mathcal{W})}$ and the reference $I_{ref}$) across the methods to obtain the output and compare it with the \GroundTruth $I_{FP}$.

The results in Table~\ref{table:ablation_outpaint} demonstrate that Outpaint Fusion outperforms both alternative approaches across all the metrics. In particular, it achieves the highest cPSNR and cSSIM scores while attaining a substantially lower perceptual distance (cLPIPS).
Thus, it minimizes photometric inconsistencies while preserving perceptual quality.

\vspace{1mm}
\noindent \textbf{Warp Parameterization (Global-to-Local Design).}
\label{subsec:ablation_warp}
As described in Sec.~\ref{subsec:al_bl}, the alignment decoder follows a global-to-local design, where a learned coarse warp is refined by residual predictions.
An alternative family of designs constrains the warp through a global planar homography.
To isolate the effect of this constraint, we fit a global homography with RANSAC (3-pixel threshold) to the 500 most confident correspondences predicted by our own model and substitute it for the dense field, keeping all the other components fixed. Hereafter, the learned dense warp is denoted Dense and this planar substitute Homo (Table~\ref{table:ablation_warp}).
This procedure can be interpreted as approximating the learned dense warp with its best-fit planar model.

Table~\ref{table:ablation_warp} summarizes the results.
Dense outperforms Homo by 2.87--3.54 in the expanded-region PSNR of unrounded per-pair means, winning on 86.3--91.8\% of the pairs across the task--mask settings.
For the FP task with the raw mask, the mean per-pair difference over the 4{,}330 pairs with non-empty expanded regions is $\Delta = +3.54$.
The same ordering holds for cLPIPS@0.2, for SSIM computed over the same expanded regions, and for GeoMask-PSNR restricted to the newly expanded region.
Moreover, the margin persists in the lowest-overlap bin ($+1.78$ for overlap ratios below 0.3) and grows as the overlap ratio increases ($+3.81$ for 0.7--1.0).
Stratifying the same comparison by texture strength (Laplacian variance of the \GroundTruth expanded region) and parallax magnitude (mean L2 norm of the \GroundTruth dense-warp flow) yields the same conclusion in every stratum.
Table~\ref{table:ablation_warp_cross} cross-tabulates all three axes with a median split ($2 \times 2 \times 2 = 8$ cells): Dense outperforms Homo in every cell ($\Delta = +3.15$ to $+4.02$, win rates 87.8--95.4\,\%).
The most challenging cell is the lower-overlap, lower-texture, and higher-parallax condition ($N = 931$, $\Delta = +3.15$, win rate 87.8\,\%).
On single-axis splits, the gap remains nearly constant across texture quartiles ($\Delta = +3.23$ to $+3.77$) and decreases mildly with parallax ($\Delta = +4.04$ at Q1 to $+2.79$ at Q4).
These results indicate that any regularization benefit of the homography is outweighed by the representational mismatch of the planar model.
On 8.2\% of the pairs, Homo matches or exceeds Dense; qualitative inspection suggests that many of these cases are near-planar.
This is consistent with the geometry of the benchmark itself: a single homography fitted to the \GroundTruth warp of each test pair explains only a minority of the correspondences (a median inlier ratio of 46.5\% at 3 px), only 4.2\% of the pairs are near-planar ($>$80\% inliers), and 58.6\% are strongly non-planar ($<$50\% inliers).
In the overlapping region, the outputs of the two variants are identical by construction, as the reference image is pasted there (Sec.~\ref{subsec:out_fusion}).

The above ablation shows that a global homography alone is insufficient.
A natural follow-up question is whether, within a global-to-local design, a homography still serves as a useful coarse initialization.
UDIS2~\cite{udis2}, compared in all our tables, is a learned realization of this global-to-local strategy that regresses a homography and refines it with TPS-based local correction.
UDIS2 shows the same tendency on the expanded regions (Table~\ref{table:exp_region}).
To test the initialization directly, we trained a variant called H-Init.
In H-Init, the homography from the Homo ablation serves as the coarse initialization of the alignment decoder, and the convolutional refiners learn a residual on top of it.
This strategy is analogous to the pipeline adopted in UDIS2.
H-Init and Dense share identical training data, optimizer, learning-rate schedule, loss, and iteration count.
The only difference is the coarse-warp initialization.
Under a matched 40{,}000-iteration budget, Dense outperforms H-Init by $+2.06$ in expanded-region PSNR ($M_{FP} - M_{ref}$, 23.20 vs.\ 21.14, FP, raw mask).
Because this comparison uses a shorter schedule than the full model in Table~\ref{table:ablation_warp}, we do not extrapolate the gap at full convergence from this experiment alone.
The two ablations together provide converging evidence.
A global homography alone is insufficient for this benchmark.
Even within a global-to-local design, a learned dense warp outperforms homography initialization.

\begin{table*}[t]
  \centering
  \small
  \caption{Inference runtime and model complexity. The runtime is the mean $\pm$ std with the median in parentheses. $N$ counts the successfully measured pairs; runtime-measurement exclusions are distinct from the algorithmic failure counts in Table~\ref{table:exp_error}. $^{*}$The MACs of DSFN and UDIS2 depend on the content-adaptive warped canvas; the values are for a representative pair. $^{\dagger}$UDIS measurements cover only the network forward passes ($128 \times 128$ alignment and $640 \times 640$ fusion inputs) on a PyTorch port. $^{\ddagger}$Including the DINOv2 backbone (304.4M); the task-specific parameters amount to 203.9M.}
  \vspace{-0.5em}
  \label{table:runtime}
  \setlength{\tabcolsep}{6pt}
  \begin{tabular}{l l c c c c l}
    \toprule
    Method & venue & Runtime [s/pair]$\downarrow$ & Params & T MACs$\downarrow$ & Output resolution & Condition \\
    \midrule
    APAP\cite{zaragoza13,zaragoza14} & CVPR'13 / TPAMI'14 & 51.99 $\pm$ 50.06 (42.83) & -- & -- & near input & CPU, $N$=4,326 \\
    VFISNet\cite{vfisnet} & JVCIR'20 & 0.118 $\pm$ 0.022 (0.117) & 70.5M & 0.057 & near input & $N$=4,523 \\
    UDIS\cite{udis} & TIP'21 & 0.058 $\pm$ 0.502 (0.050)$^{\dagger}$ & 20.3M$^{\dagger}$ & 0.044$^{\dagger}$ & near input & $N$=4,523 \\
    UDIS2\cite{udis2} & ICCV'23 & 0.419 $\pm$ 0.822 (0.341) & 86.7M & 0.82$^{*}$ & near input & $N$=4,457 \\
    DSFN\cite{dsfn} & NeurIPS'25 & 0.580 $\pm$ 1.422 (0.518) & 87.3M & 0.83$^{*}$ & near input & $N$=4,523 \\
    FoVE-Former (FP+PC) & -- & 2.711 $\pm$ 1.204 (2.452) & 508.3M$^{\ddagger}$ & 2.97 & $7424 \times 4176$ & $N$=4,523 \\
    \bottomrule
  \end{tabular}
\end{table*}

\begin{figure*}[t]
\begin{center}
    \includegraphics[clip, trim=0cm 0cm 0cm 0cm, width=\linewidth]{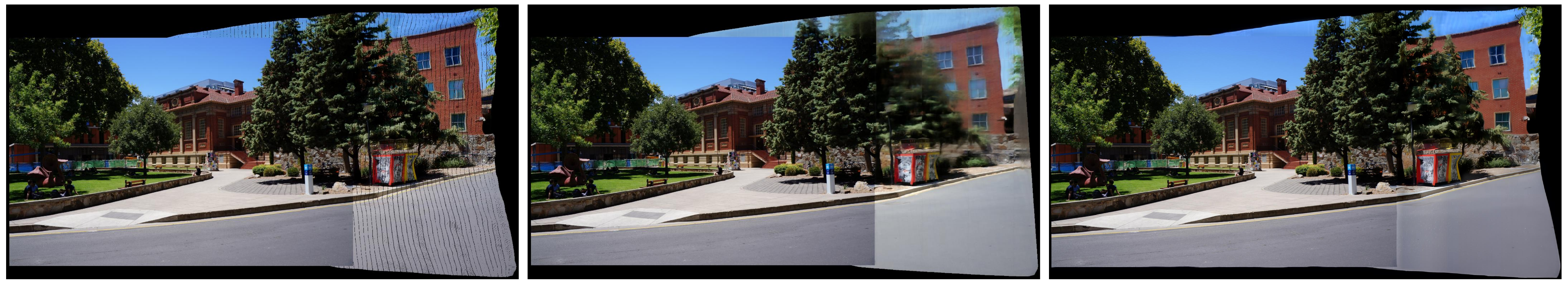}\\
    \vspace{-0.5em}
    \makebox[\linewidth][c]{%
      \begin{footnotesize}
        \parbox{0.33\linewidth}{\centering (a) $\hat{I}_{FP}$}%
        \parbox{0.33\linewidth}{\centering (b) $\hat{I}_{PC}$}%
        \parbox{0.34\linewidth}{\centering (c) $\hat{I}_{PC}$ (generative)}%
      \end{footnotesize}
    }
    \vspace{-1.5em}
    \caption{Completion strategy comparison on a scene from the RWCC collection~\cite{tris}, using the APAP garden image set distributed by Zaragoza et al.~\cite{zaragoza13,zaragoza14}. (a) FP output retaining only visible pixels. (b) Deterministic PC output exhibiting blur in high-frequency regions. (c) Diffusion-based generative completion~\cite{lugmayr2022repaint,lin2024diffbir} with color harmonization, yielding perceptually sharper reconstruction.}
    \label{fig:completion_discussion}
\end{center}
\vspace{-2em}
\end{figure*}

\subsection{Inference Runtime and Model Complexity}
\label{subsec:runtime}

Table~\ref{table:runtime} compares the inference runtime and the model complexity under the same measurement protocol as Table~\ref{table:ablation_parallel}.
FoVE-Former requires 2.711 s per pair with $2.97 \times 10^{12}$ MACs.
This covers both the FP and PC stages end-to-end and renders a $7424 \times 4176$ output canvas (${\sim}3.9\times$ FoV expansion, ${\sim}15\times$ the input pixel count), whereas the baselines output near the input resolution.
Our method is thus approximately 4.7--6.5$\times$ slower than the strongest learning-based baselines (DSFN and UDIS2) while producing a substantially larger output.

\section{Limitations}
\label{sec:limitation}

Although several improvements have been achieved in our study, several challenges still remain.
First, FoVE-Former is slower and larger than the existing baselines (Table~\ref{table:runtime}).
However, it consistently achieves the best accuracy across all evaluation settings (Tables~\ref{table:exp_error}--\ref{table:exp_region}).
The current computational cost reflects a trade-off between accuracy and efficiency, and optimizing the runtime for real-time applications remains an important direction.
Second, as FoVE is currently trained on synthetic data, its learning and evaluation do not directly transfer to real-world scenarios. The incorporation of real-world data generated from LiDAR and RGB images via our method is expected to improve generalizability and practical applicability. Third, our method struggles to handle scenes with extreme lighting variations, occasionally resulting in photometric inconsistencies between input views (see the FoVE-Former (PC) output in the fourth row of Fig.~\ref{fig:wild_image}).
Fourth, the Signal-Fidelity-Conscious Completion module may introduce perceptually undesirable blur in high-frequency regions, such as the tree branch area in the upper-left of $\hat{I}_{PC}$ in Fig.~\ref{fig:vc-cv_limit},  the rooftop structures in the top-left of Fig.~\ref{fig:wild_image}, and the flower meadow area in the bottom of Fig.~\ref{fig:wild_image_natural}. 
This issue potentially reflects the well-known trade-off between perception and distortion~\cite{blau2018perception,blau20182018}. Depending on the application, it can be preferable to adopt a perceptually driven probabilistic completion module or explore hybrid approaches that aim to overcome this trade-off.
Fig.~\ref{fig:completion_discussion} demonstrates this potential using a scene from the RWCC collection~\cite{tris}. Replacing the deterministic completion with off-the-shelf generative diffusion models~\cite{lugmayr2022repaint,lin2024diffbir} effectively suppresses the blur in $\hat{I}_{PC}$, producing perceptually sharper results at the cost of strict signal fidelity.

\section{Conclusion}

This study introduced FoVE, the first framework to enable the iterative improvement of FoV expansion models, with a focus on photometric and geometric fidelity.
To achieve this, we first defined the desired consistency for the model output.
Second, we proposed the complementary Fidelity-Preserving (FP) and Pixel Completion (PC) tasks to facilitate both fidelity-oriented studies and downstream applications.
Third, we introduced model evaluation strategies on the basis of the proper region of the reconstructed image, using GeoMask and Marginally Cropped Metric.
Additionally, to embody this formulation, we proposed SimFoVEDS, a large-scale synthetic dataset including various challenging scenes, 
and FoVE-Former, a baseline model that demonstrates effective and consistency-preserving FoV expansion in both photometric and geometric aspects. 
Our proposed fidelity-oriented framework establishes a foundation for systematic FoVE research and demonstrates strong zero-shot capability on unseen real-world image pairs.

Future directions include geometry-aware extensions such as depth estimation and self-calibrated 3D reconstruction via DUSt3R~\cite{wang2024dust3r} for real-world adaptation.

\section*{Data availability}
The dataset and code are available at \url{https://toyotafrc.github.io/FoVE-Proj/}.

\section*{Acknowledgments}
The authors would like to express their sincere gratitude to Dr. Shintaro Yoshizawa, Mr. Kazuhiro Shintani, Mr. Yuto Mori, and Dr. Shigemichi Matsuzaki of the Frontier Research Center, Toyota Motor Corporation, for their valuable advice and support throughout this study. The authors would like to thank Editage (\url{www.editage.jp}) for English language editing. The authors used ChatGPT (\url{www.chatgpt.com}) to improve the clarity of the writing. The authors reviewed and edited all AI-assisted text and take full responsibility for the published article.

\bibliographystyle{elsarticle-num} 
\bibliography{reference}

\begin{thebibliography}{10}
\expandafter\ifx\csname url\endcsname\relax
  \def\url#1{\texttt{#1}}\fi
\expandafter\ifx\csname urlprefix\endcsname\relax\def\urlprefix{URL }\fi
\expandafter\ifx\csname href\endcsname\relax
  \def\href#1#2{#2} \def\path#1{#1}\fi

\bibitem{10064053}
M.~Fu, H.~Liang, C.~Zhu, Z.~Dong, R.~Sun, Y.~Yue, Y.~Yang, Image stitching
  techniques applied to plane or {3-D} models: A review, IEEE Sensors Journal
  23~(8) (2023) 8060--8079.

\bibitem{wei2019survey}
W.~Lyu, Z.~Zhou, L.~Chen, Y.~Zhou, A survey on image and video stitching,
  Virtual Reality \& Intelligent Hardware 1~(1) (2019) 55--83.

\bibitem{brown2007automatic}
M.~Brown, D.~G. Lowe, Automatic panoramic image stitching using invariant
  features, IJCV 74 (2007) 59--73.

\bibitem{zhang2015casual}
F.~Zhang, F.~Liu, Casual stereoscopic panorama stitching, in: CVPR, 2015.

\bibitem{du2014image}
R.~Du, T.~Padir, Image stitching techniques for an intelligent portable aerial
  surveillance system, in: TePRA, IEEE, 2014.

\bibitem{bu2016map2dfusion}
S.~Bu, Y.~Zhao, G.~Wan, Z.~Liu, {Map2DFusion}: Real-time incremental {UAV}
  image mosaicing based on monocular {SLAM}, in: IROS, 2016.

\bibitem{yu2024nerf}
R.~Yu, J.~Liu, Z.~Zhou, S.~X. Huang, {NeRF}-enhanced outpainting for faithful
  field-of-view extrapolation, in: ICRA, IEEE, 2024.

\bibitem{mildenhall2020nerf}
B.~Mildenhall, P.~P. Srinivasan, M.~Tancik, J.~T. Barron, R.~Ramamoorthi,
  R.~Ng, {NeRF}: Representing scenes as neural radiance fields for view
  synthesis, in: ECCV, 2020.

\bibitem{kerbl3Dgaussians}
B.~Kerbl, G.~Kopanas, T.~Leimk{\"u}hler, G.~Drettakis, 3d gaussian splatting
  for real-time radiance field rendering, ACM TOG 42~(4) (July 2023).

\bibitem{udis}
L.~Nie, C.~Lin, K.~Liao, S.~Liu, Y.~Zhao, Unsupervised deep image stitching:
  Reconstructing stitched features to images, {IEEE} TIP 30 (2021) 6184--6197.

\bibitem{udis2}
L.~Nie, C.~Lin, K.~Liao, S.~Liu, Y.~Zhao, Parallax-tolerant unsupervised deep
  image stitching, in: ICCV, 2023.

\bibitem{vfisnet}
L.~Nie, C.~Lin, K.~Liao, M.~Liu, Y.~Zhao, A view-free image stitching network
  based on global homography, Journal of Visual Communication and Image
  Representation 73 (2020) 102950.

\bibitem{zaragoza13}
J.~Zaragoza, T.-J. Chin, M.~Brown, D.~Suter, As-projective-as-possible image
  stitching with {Moving DLT}, in: CVPR, 2013.

\bibitem{Lin2012Aligning}
W.-Y. Lin, L.~Liu, Y.~Matsushita, K.-L. Low, S.~Liu, Aligning images in the
  wild, in: CVPR, 2012.

\bibitem{kweon2023pixel}
H.~Kweon, H.~Kim, Y.~Kang, Y.~Yoon, W.~Jeong, K.-J. Yoon, Pixel-wise warping
  for deep image stitching, in: AAAI, 2023.

\bibitem{wang2020review}
Z.~Wang, Z.~Yang, Review on image-stitching techniques, Multimedia Systems
  26~(4) (2020) 413--430.

\bibitem{dsfn}
Z.~Jiang, R.~Yan, Z.~Zhang, B.~Zhang, J.~Liu, Depth-supervised fusion network
  for seamless-free image stitching, in: NeurIPS, 2025.

\bibitem{Jia2021LPC}
Q.~Jia, Z.~Li, X.~Fan, H.~Zhao, S.~Teng, X.~Ye, L.~J. Latecki, Leveraging
  line-point consistence to preserve structures for wide parallax image
  stitching, in: CVPR, 2021.

\bibitem{Liao2020SinglePerspective}
T.~Liao, N.~Li, Single-perspective warps in natural image stitching, IEEE TIP
  29 (2020) 724--735.

\bibitem{Xie2024SRStitcher}
Z.~Xie, W.~Zhao, X.~Liu, J.~Zhao, N.~Jia, Reconstructing the image stitching
  pipeline: Integrating fusion and rectangling into a unified inpainting model,
  in: NeurIPS, 2024.

\bibitem{kim_wacv2024}
M.~Kim, J.~Lee, B.~Lee, S.~Im, K.~H. Jin, Implicit neural image stitching with
  enhanced and blended feature reconstruction, in: WACV, 2024.

\bibitem{oquab2023dinov2}
M.~Oquab, T.~Darcet, T.~Moutakanni, H.~Vo, M.~Szafraniec, V.~Khalidov,
  P.~Fernandez, D.~Haziza, F.~Massa, A.~El-Nouby, et~al., {DINOv2}: Learning
  robust visual features without supervision, Transactions on Machine Learning
  Research (2024).

\bibitem{Peleg2000Mosaicing}
S.~Peleg, B.~Rousso, A.~Rav-Acha, A.~Zomet, Mosaicing on adaptive manifolds,
  IEEE TPAMI 22~(10) (2000) 1144--1154.

\bibitem{Brown2003Recognising}
M.~Brown, D.~Lowe, Recognising panoramas, in: ICCV, 2003.

\bibitem{Jia2023PixelWiseAlignment}
Q.~Jia, X.~Feng, Y.~Liu, X.~Fan, L.~J. Latecki, Learning pixel-wise alignment
  for unsupervised image stitching, in: ACM MM, 2023.

\bibitem{Dai2021EdgeguidedCN}
Q.~Dai, F.~Fang, J.~Li, G.~Zhang, A.~Zhou, Edge-guided composition network for
  image stitching, Pattern Recognit. 118 (2021) 108019.

\bibitem{li2019cross}
J.~Li, K.~Yu, Y.~Zhao, Y.~Zhang, L.~Xu, Cross-reference stitching quality
  assessment for 360$^{\circ}$ omnidirectional images, in: ACM MM, 2019.

\bibitem{song2022weakly}
D.-Y. Song, G.~Lee, H.~Lee, G.-M. Um, D.~Cho, Weakly-supervised stitching
  network for real-world panoramic image generation, in: ECCV, 2022.

\bibitem{lai2020video}
W.-S. Lai, O.~Gallo, J.~Gu, D.~Sun, M.-H. Yang, J.~Kautz, Video stitching for
  linear camera arrays, in: 30th British Machine Vision Conference, BMVC 2019,
  2019.

\bibitem{zhang2025acdis}
Z.~Zhang, J.~Ge, Z.~Jiang, M.~Zhang, J.~Liu, Image stitching in adverse
  condition: A bidirectional-consistency learning framework and benchmark, in:
  NeurIPS, 2025.

\bibitem{Nie2022EdgePreserved}
L.~Nie, C.~Lin, K.~Liao, Y.~Zhao, Learning edge-preserved image stitching from
  multi-scale deep homography, Neurocomputing 491 (2022) 533--543.

\bibitem{Levin2004GradientStitching}
A.~Levin, A.~Zomet, S.~Peleg, Y.~Weiss, Seamless image stitching in the
  gradient domain, in: ECCV, 2004.

\bibitem{Uyttendaele2001GhostingRemoval}
M.~Uyttendaele, A.~Eden, R.~Szeliski, Eliminating ghosting and exposure
  artifacts in image mosaics, in: CVPR, 2001.

\bibitem{dual_homo_warp}
J.~Gao, S.~J. Kim, M.~S. Brown, Constructing image panoramas using
  dual-homography warping, in: CVPR, 2011.

\bibitem{Lee2020WarpingResidual}
K.-Y. Lee, J.-Y. Sim, Warping residual based image stitching for large
  parallax, in: CVPR, 2020.

\bibitem{Herrmann2018OCIS}
C.~Herrmann, C.~Wang, R.~S. Bowen, E.~Keyder, R.~Zabih, Object-centered image
  stitching, in: ECCV, 2018.

\bibitem{Zhang2014ParallaxStitching}
F.~Zhang, F.~Liu, Parallax-tolerant image stitching, in: CVPR, 2014.

\bibitem{stitch_orb}
G.~Wang, Z.~Zhai, B.~Xu, Y.~Cheng, A parallel method for aerial image stitching
  using {ORB} feature points, in: ICIS, 2017.

\bibitem{detone2016deep}
D.~DeTone, T.~Malisiewicz, A.~Rabinovich, Deep image homography estimation,
  arXiv (2016).

\bibitem{Tang2024MGHE-Net}
Y.~Tang, S.~Tian, P.~Shuai, Y.~Duan, {MGHE-Net}: A transformer-based multi-grid
  homography estimation network for image stitching, IEEE Access 12 (2024)
  49216--49227.

\bibitem{Xue2023ElasticWarping}
F.~Xue, D.~Zheng, Elastic warping with global linear constraints for parallax
  image stitching, in: Proceedings of the 15th International Conference on
  Advanced Computational Intelligence (ICACI), 2023, pp. 1--6.

\bibitem{li2017parallax}
J.~Li, Z.~Wang, S.~Lai, Y.~Zhai, M.~Zhang, Parallax-tolerant image stitching
  based on robust elastic warping, IEEE TMM 20~(7) (2018) 1672--1687.

\bibitem{cai2025objgsp}
W.~Cai, W.~Yang, Object-level geometric structure preserving for natural image
  stitching, in: AAAI, 2025.

\bibitem{NIPS2017_3f5ee243}
A.~Vaswani, N.~Shazeer, N.~Parmar, J.~Uszkoreit, L.~Jones, A.~N. Gomez,
  {\L}.~Kaiser, I.~Polosukhin, Attention is all you need, in: NIPS, 2017.

\bibitem{edstedt2023roma}
J.~Edstedt, Q.~Sun, G.~Bökman, M.~Wadenbäck, M.~Felsberg, {RoMa: Robust Dense
  Feature Matching}, in: CVPR, 2024.

\bibitem{DBLP:journals/corr/SimonyanZ14a}
K.~Simonyan, A.~Zisserman, Very deep convolutional networks for large-scale
  image recognition, in: ICLR, 2015.

\bibitem{xu2023fdvit}
Y.~Xu, C.~Li, D.~Li, X.~Sheng, F.~Jiang, L.~Tian, A.~Sirasao, {FDViT}: Improve
  the hierarchical architecture of vision transformer, in: ICCV, 2023.

\bibitem{chang2023making}
S.~Chang, P.~Wang, M.~Lin, F.~Wang, D.~J. Zhang, R.~Jin, M.~Z. Shou, Making
  vision transformers efficient from a token sparsification view, in: CVPR,
  2023.

\bibitem{Nie_2022_CVPR}
L.~Nie, C.~Lin, K.~Liao, S.~Liu, Y.~Zhao, Deep rectangling for image stitching:
  A learning baseline, in: CVPR, 2022.

\bibitem{ma2024correcting}
Y.~Ma, W.~Yang, J.~Liu, Correcting diffusion-based perceptual image compression
  with privileged end-to-end decoder, in: ICML, 2024.

\bibitem{yue2023resshift}
Z.~Yue, J.~Wang, C.~C. Loy, {ResShift}: Efficient diffusion model for image
  super-resolution by residual shifting, in: NeurIPS, 2023.

\bibitem{blau2018perception}
Y.~Blau, T.~Michaeli, The perception-distortion tradeoff, in: CVPR, 2018.

\bibitem{blau20182018}
Y.~Blau, R.~Mechrez, R.~Timofte, T.~Michaeli, L.~Zelnik-Manor, The 2018 {PIRM}
  challenge on perceptual image super-resolution, in: ECCVW, 2018.

\bibitem{dai2017deformable}
J.~Dai, H.~Qi, Y.~Xiong, Y.~Li, G.~Zhang, H.~Hu, Y.~Wei, Deformable
  convolutional networks, in: ICCV, 2017.

\bibitem{wang2023internimage}
W.~Wang, J.~Dai, Z.~Chen, Z.~Huang, Z.~Li, X.~Zhu, X.~Hu, T.~Lu, L.~Lu, H.~Li,
  et~al., {InternImage}: Exploring large-scale vision foundation models with
  deformable convolutions, in: CVPR, 2023.

\bibitem{depth_anything_v2}
L.~Yang, B.~Kang, Z.~Huang, Z.~Zhao, X.~Xu, J.~Feng, H.~Zhao, {Depth Anything
  V2}, NeurIPS (2024).

\bibitem{unrealengine}
{Epic Games}, {Unreal Engine 5},
  \url{https://www.unrealengine.com/en-US/unreal-engine-5} [Accessed:
  (2024-3-18)].

\bibitem{flynn2016deepstereo}
J.~Flynn, I.~Neulander, J.~Philbin, N.~Snavely, {DeepStereo}: Learning to
  predict new views from the world's imagery, in: CVPR, 2016.

\bibitem{Zamir2021Restormer}
S.~W. Zamir, A.~Arora, S.~Khan, M.~Hayat, F.~S. Khan, M.-H. Yang, Restormer:
  Efficient transformer for high-resolution image restoration, in: CVPR, 2022.

\bibitem{niklaus2020softmax}
S.~Niklaus, F.~Liu, Softmax splatting for video frame interpolation, in: CVPR,
  2020.

\bibitem{zaragoza14}
J.~Zaragoza, T.-J. Chin, Q.-H. Tran, M.~Brown, D.~Suter,
  As-projective-as-possible image stitching with {Moving DLT}, IEEE TPAMI
  36~(7) (2014) 1285--1298.

\bibitem{loshchilov2018decoupled}
I.~Loshchilov, F.~Hutter, Decoupled weight decay regularization, in: ICLR,
  2019.

\bibitem{torchmultisteplr}
{PyTorch}, {MultiStepLR},
  \url{https://pytorch.org/docs/stable/generated/torch.optim.lr_scheduler.MultiStepLR.html}
  [Accessed: 2025-05-01].

\bibitem{tris}
Z.~Jiang, X.~Li, J.~Liu, X.~Fan, R.~Liu, Towards robust image stitching: An
  adaptive resistance learning against compatible attacks, in: AAAI, 2024.

\bibitem{sva}
W.-Y. Lin, S.~Liu, Y.~Matsushita, T.-T. Ng, L.-F. Cheong, Smoothly varying
  affine stitching, in: CVPR, 2011.

\bibitem{niswgsp}
Y.-S. Chen, Y.-Y. Chuang, Natural image stitching with the global similarity
  prior, in: ECCV, 2016.

\bibitem{herrmann2018robust}
C.~Herrmann, C.~Wang, R.~S. Bowen, E.~Keyder, M.~Krainin, C.~Liu, R.~Zabih,
  Robust image stitching with multiple registrations, in: ECCV, 2018.

\bibitem{sphp}
C.-H. Chang, Y.~Sato, Y.-Y. Chuang, Shape-preserving half-projective warps for
  image stitching, in: CVPR, 2014.

\bibitem{aanap}
C.-C. Lin, S.~Pankanti, K.~N. Ramamurthy, A.~Y. Aravkin, Adaptive
  as-natural-as-possible image stitching, in: CVPR, 2015.

\bibitem{zhang2020content}
Y.~Zhang, Y.-K. Lai, F.-L. Zhang, Content-preserving image stitching with
  piecewise rectangular boundary constraints, IEEE TVCG 27~(7) (2021)
  3198--3212.

\bibitem{lugmayr2022repaint}
A.~Lugmayr, M.~Danelljan, A.~Romero, F.~Yu, R.~Timofte, L.~Van~Gool, {RePaint}:
  Inpainting using denoising diffusion probabilistic models, in: CVPR, 2022.

\bibitem{lin2024diffbir}
X.~Lin, J.~He, Z.~Chen, Z.~Lyu, B.~Dai, F.~Yu, Y.~Qiao, W.~Ouyang, C.~Dong,
  {DiffBIR}: Toward blind image restoration with generative diffusion prior,
  in: ECCV, 2024.

\bibitem{wang2024dust3r}
S.~Wang, V.~Leroy, Y.~Cabon, B.~Chidlovskii, J.~Revaud, {DUSt3R}: Geometric
  {3D} vision made easy, in: CVPR, 2024.

\end{thebibliography}

\section*{Author biographies}
\vspace{2pt}
\noindent\begin{minipage}[t]{0.30\linewidth}\vspace{0pt}\includegraphics[width=\linewidth]{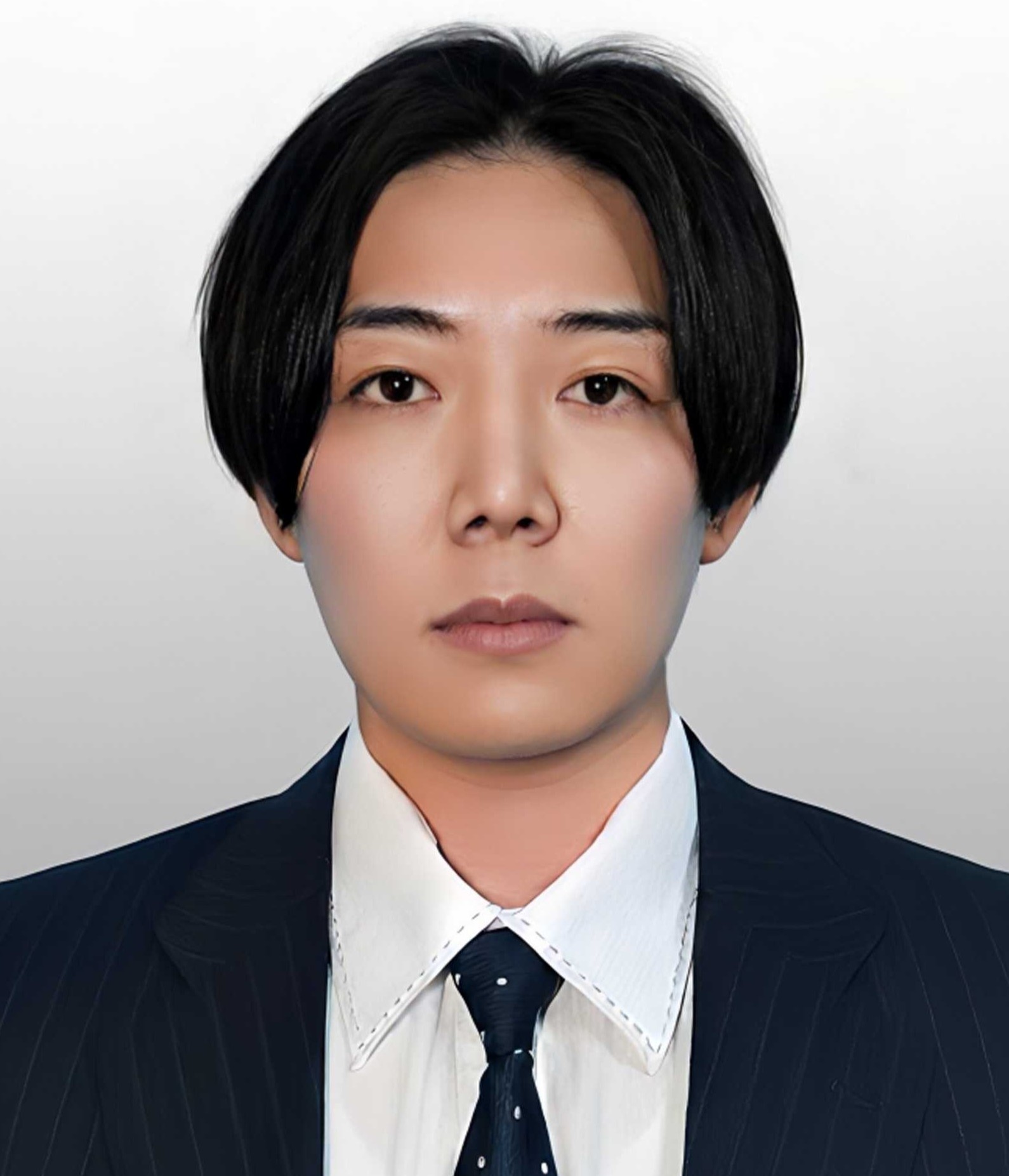}\end{minipage}\hfill
\begin{minipage}[t]{0.66\linewidth}\vspace{0pt}\small\textbf{Yuki Kondo} received the B.Eng. degree from Toyota Technological Institute, Japan, in 2022. He has been with Toyota Motor Corporation, Japan, since 2013, and with its Frontier Research Center since 2022. Since 2025, he has also been a Ph.D. student at Toyota Technological Institute. He received the Best Practical Paper Award at MVA2021 and the Encouragement Award from IPSJ SIG-CVIM in 2024. He served as a Technical Event Chair of MVA2023 and MVA2025, where he organized challenges on small object detection and tracking. He is currently a Technical Event Chair of MVA2027 and a Tutorial Chair of ACCV2026. He has served as a reviewer for CVPR, AAAI, IEEE TMM, CVIU, Advanced Robotics, and IEICE TIS. His research interests include image stitching, super-resolution, small object recognition, and robotic vision.\end{minipage}\par\bigskip

\noindent\begin{minipage}[t]{0.30\linewidth}\vspace{0pt}\includegraphics[width=\linewidth]{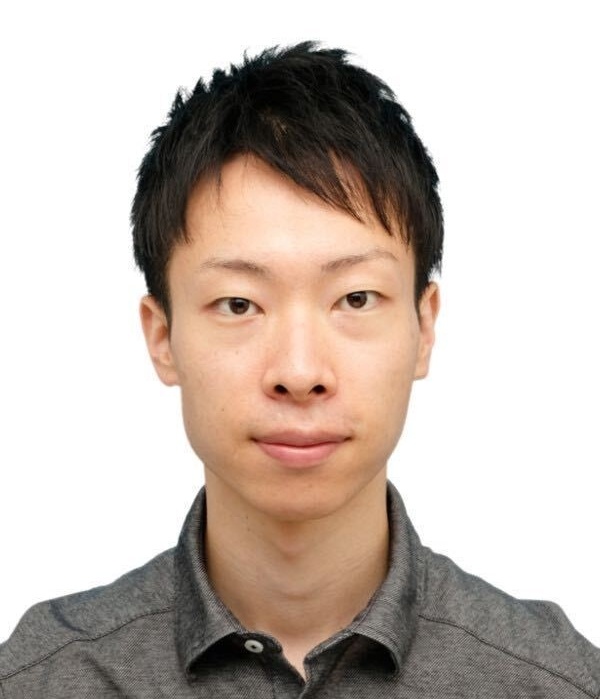}\end{minipage}\hfill
\begin{minipage}[t]{0.66\linewidth}\vspace{0pt}\small\textbf{Takayuki Kanai} received his M.S. degree from the University of Tokyo, Japan, in 2020. He is a researcher at the Frontier Research Center, Toyota Motor Corporation. From 2022 to 2023, he was with Toyota Research Institute. His research interests include robotics, computer vision, and machine learning, particularly self-supervised perception, camera self-calibration, visual odometry, and robot imitation learning. He develops robust perception and learning methods for autonomous systems and mobile manipulators.\end{minipage}\par\bigskip

\noindent\begin{minipage}[t]{0.30\linewidth}\vspace{0pt}\includegraphics[width=\linewidth]{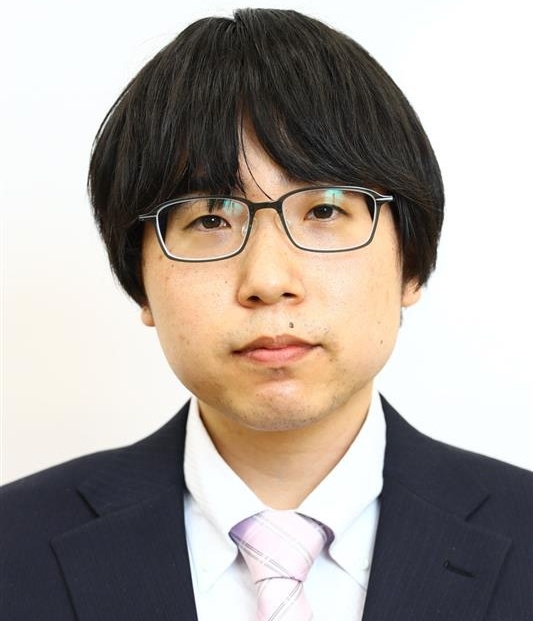}\end{minipage}\hfill
\begin{minipage}[t]{0.66\linewidth}\vspace{0pt}\small\textbf{Kota Shinjo} received his B.Eng. degree from Toyota Technological Institute, Japan, in 2023. He is currently a researcher at the Frontier Research Center, Toyota Motor Corporation. His research interests include computer vision, machine learning, and robotics, particularly image restoration, 3D perception, and vision-language models. He is also interested in improving the robustness and generalization of perception and learning systems across different environments and domains. His recent work focuses on learning-based visual recognition and robot learning for applications in real-world environments.\end{minipage}\par\bigskip

\noindent\begin{minipage}[t]{0.30\linewidth}\vspace{0pt}\includegraphics[width=\linewidth]{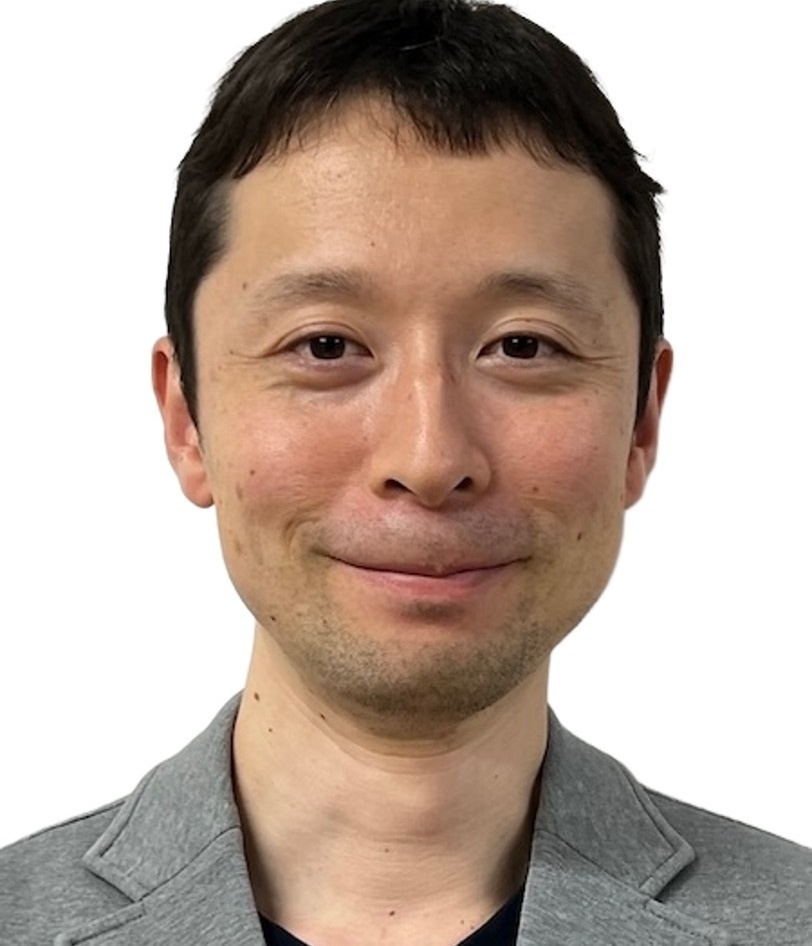}\end{minipage}\hfill
\begin{minipage}[t]{0.66\linewidth}\vspace{0pt}\small\textbf{Ken Sakurada} received the Ph.D. degree in information sciences from Tohoku University in 2015. From 2013 to 2014, he was a Visiting Researcher at Carnegie Mellon University. He was a Postdoctoral Researcher at Tokyo Institute of Technology from 2015 to 2016, an Assistant Professor at Nagoya University from 2016 to 2018, and a Senior Researcher at the National Institute of Advanced Industrial Science and Technology from 2018 to 2024. Since 2024, he has been an Associate Professor at Kyoto University. He has also been a Specially Appointed Associate Professor at The University of Osaka since 2025. His research interests include computer vision, event-based sensing, and spatial perception for robotics and autonomous driving. He received the Best Application Paper Honorable Mention Award at ACCV 2014.\end{minipage}\par\bigskip

\end{document}